\documentclass[journal]{IEEEtran}
\usepackage[T1]{fontenc}
\usepackage[utf8]{inputenc}
\usepackage{amsmath,amssymb,bm}
\usepackage{graphicx,booktabs,array,multirow,makecell}
\usepackage{cite,microtype,xurl}
\usepackage{placeins}
\usepackage[hidelinks]{hyperref}
\ifdefined\pdfcompresslevel
\fi
\graphicspath{{figures/}}
\hypersetup{pdftitle={AnyGSLoc: Primitive-Decoupled Visual Localization from Prebuilt Gaussian Scenes},pdfauthor={Qiyuan Shen, Chunxiang Wang, Ming Yang},pdfsubject={Visual localization from prebuilt Gaussian scenes},pdfkeywords={visual localization, Gaussian splatting, map construction}}
\providecommand{\tightlist}{\setlength{\itemsep}{0pt}\setlength{\parskip}{0pt}}
\newcommand{\widefigurewidth}{\textwidth}
\title{AnyGSLoc: Primitive-Decoupled Visual~Localization from Prebuilt Gaussian Scenes}
\author{Qiyuan~Shen, Chunxiang~Wang, and Ming~Yang%
  \thanks{The authors are with the School of Automation and Intelligent Sensing, Shanghai Jiao Tong University, Shanghai, China.}%
  \thanks{Corresponding author: Ming Yang (e-mail: mingyang@sjtu.edu.cn).}%
  \thanks{This work has been submitted to the IEEE for possible publication.
    Copyright may be transferred without notice, after which this version may no longer be accessible.}}

\IEEEaftertitletext{\vspace{-2\baselineskip}}
\begin{document}
\bstctlcite{IEEEauthorcontrol}
\maketitle
\begin{abstract}
Visual localization directly from prebuilt Gaussian scenes has practical limitations: query-time rendering adds latency, and landmark positions derived from Gaussian centers or rendered depths can deviate from 3D surface points of image features. We present AnyGSLoc, which converts these scenes into standalone landmark maps for single-stage pose estimation even when original mapping images are unavailable. Instead of inheriting primitive-coupled positions, AnyGSLoc performs \emph{primitive-decoupled} reconstruction by triangulating verified feature tracks across rendered views. Rendered RGB structure, opacity, and depth filter unreliable detections before matching, while view-balanced fusion reduces viewpoint-sampling bias. Localization-oriented selection combines individual reliability with marginal gains in view coverage and 6-DoF pose information. Storing only 3D coordinates and descriptors enables global 2D--3D matching and PnP-RANSAC without online rendering. Across 24 public and 5 new outdoor scenes, AnyGSLoc achieves state-of-the-art accuracy with lower storage and latency. On Cambridge Landmarks, it reaches 8.54~cm median and 19.74~cm mean translation error using a 25.4~MB map in 74.2~ms, cutting mean error by 86.9\%, map size by 75.6\%, and runtime by 95.3\% over ULF-Loc. Further experiments demonstrate generalization across Gaussian representations and local feature extractors, cross-device localization, and visual odometry drift suppression. Code and benchmark will be released upon acceptance.

\end{abstract}
\begin{IEEEkeywords}
Visual localization, Gaussian splatting, map construction, landmark selection.
\end{IEEEkeywords}
\section{Introduction}\label{sec:introduction}

Robots need accurate, low-latency global pose recovery to navigate mapped environments. Visual localization meets this need by estimating the 6-DoF camera pose of a query image \cite{hloc,epnp}. Gaussian splatting is now widely used for scene reconstruction and robotic mapping \cite{gs3d,gs2d,matcha,radiance_slam_survey}, making prebuilt Gaussian scenes a practical mapping resource---especially when original mapping images are unavailable due to privacy restrictions, storage constraints, or workflows that share only the reconstructed scene. Yet many Gaussian-based localizers rely on the scene at query time for photometric alignment \cite{gsloc} or iterative pose refinement \cite{gscpr,stdloc,ugsloc,ulfloc}, adding computation and latency.

\begin{figure}[!t]
\centering
\includegraphics[width=0.88\linewidth]{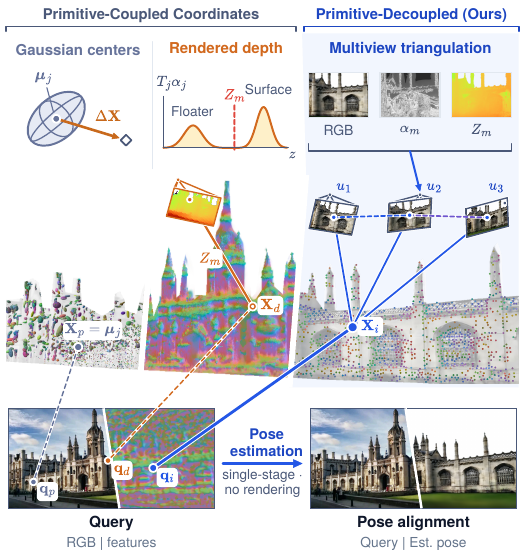}
\caption{A continuous King's College panorama compares primitive-coupled Gaussian centers and rendered-depth back-projections (distorted by bimodal ray weights along one viewing ray) with primitive-decoupled multiview triangulation over descriptor-PCA landmarks. Lower panels show 2D--3D query matches (RGB and features), single-stage pose estimation without rendering, and visual alignment at the estimated pose (Query and Est.\ pose).}
\label{fig:motivation}
\end{figure}

To avoid online rendering, recent direct-matching localizers attach descriptors to Gaussian primitives or back-project 2D keypoints using rendered depth \cite{splatloc,stdloc,ulfloc,splitgsloc}. However, such \emph{primitive-coupled} designs conflate volumetric rendering primitives with repeatable 3D landmarks. A Gaussian center marks the centroid of a radiance ellipsoid rather than a surface corner, while alpha-composited depth averages contributions along an entire ray---pulling back-projected points toward foreground floaters and yielding view-dependent 3D coordinates for the same physical feature (\hyperref[fig:motivation]{Fig.~\ref*{fig:motivation}}). Surface regularization sharpens rendered depth \cite{gs2d,matcha} yet still cannot guarantee consistent 3D positions at detected keypoints. Rather than tying landmarks to rendering primitives, we return to a foundational principle of classical multiview geometry \cite{colmap}: 3D landmarks should be defined by multiview feature tracks across images. We therefore propose \emph{primitive-decoupled} reconstruction, rendering calibrated views from the Gaussian scene and recovering 3D landmarks by triangulating verified feature tracks.

Turning rendered views into a compact, reliable localization map nevertheless poses two key challenges. First, rendering artifacts and uneven viewpoint sampling degrade per-landmark reconstruction. Semi-transparent floaters, alpha-blended occlusion boundaries, and over-smoothed textures create unstable keypoints away from fixed 3D surfaces. Because track construction chains pairwise matches across views, even a single false match can merge distinct structures before post-matching geometric verification \cite{ulfloc}, corrupting triangulated positions. Even along valid tracks, dense sampling on parts of a mapping trajectory biases averaged descriptors toward dominant viewing directions. Second, retaining every reconstructed landmark increases map storage and online matching cost. Selecting landmarks by individual reliability alone can leave some viewpoints with too few correspondences. Even when a view retains enough visible or distinctive landmarks \cite{minimal_scene,hybrid_compression,scenesqueezer}, their geometric constraints can still be redundant, leaving some pose directions poorly constrained.

We present AnyGSLoc, a visual localization framework that converts a prebuilt Gaussian scene offline into a compact, standalone coordinate--descriptor map for single-stage 2D--3D pose estimation without requiring original mapping images (\hyperref[fig:overview]{Fig.~\ref*{fig:overview}}). To address the first challenge, AnyGSLoc filters unreliable detections before matching and reconstructs landmarks from verified multiview tracks through fixed-pose triangulation and view-balanced descriptor fusion. To address the second, a localization-oriented selection stage evaluates each candidate not only by individual reliability, but also by its marginal gains in view coverage and 6-DoF pose information given the landmarks already selected. Because this primitive-decoupled pipeline requires only calibrated RGB, opacity, and depth renderings---as reflected by the prefix \emph{Any}---it applies uniformly across diverse Gaussian reconstruction methods while supporting online PnP-RANSAC localization without Gaussian rendering, image retrieval, or scene-specific detector training. When original mapping images are available, AnyGSLoc+ can use feature observations from both the original images and the rendered views to build the landmark map.

In summary, our main contributions are as follows:
\begin{enumerate}
\def\labelenumi{\arabic{enumi}.}
\tightlist
\item
  We quantify the geometric discrepancy between Gaussian rendering primitives and 2D feature observations, motivating \emph{primitive-decoupled} landmark reconstruction through multiview track triangulation.
\item
  We develop a rendering-aware track reconstruction pipeline combining observation filtering, fixed-pose triangulation, and view-balanced descriptor fusion to suppress rendering artifacts and viewpoint-sampling bias.
\item
  We formulate a localization-oriented landmark selection strategy based on individual reliability and marginal gains in view coverage and 6-DoF pose information, substantially compressing map storage while preserving pose accuracy.
\item
  Across 24 public scenes and a new five-scene cross-device outdoor benchmark, AnyGSLoc achieves state-of-the-art accuracy with much lower map storage and query time, generalizing across Gaussian representations and local feature extractors while suppressing monocular visual odometry drift.
\end{enumerate}

\section{Related Work}\label{sec:related-work}

\subsection{Structure-Based Visual Localization and Map Selection}\label{sec:structure-based}

Structure-based visual localization estimates 6-DoF query poses via 2D--3D correspondences with a prebuilt landmark map \cite{hloc,epnp}, typically reconstructed from multiview feature tracks using structure-from-motion (SfM) \cite{colmap,glomap}. Advances in learned local features and matchers \cite{superpoint,r2d2,superglue,lightglue} have substantially improved correspondence robustness in hierarchical localization pipelines \cite{hloc,place_recognition_survey}, while featuremetric refinement further improves landmark geometry \cite{pixsfm}.

For large SfM maps, retaining every reconstructed point increases storage and matching cost, motivating offline landmark selection based on visibility and distinctiveness \cite{minimal_scene}, hybrid compression \cite{hybrid_compression}, or learned point pruning \cite{scenesqueezer}. Separately, observability- and information-theoretic selection has been explored in visual odometry and SLAM to retain measurements that best constrain single-frame 6-DoF pose estimation \cite{good_features,good_matching,attention}. Our work adapts multiview track reconstruction to Gaussian-rendered observations without requiring original mapping images, and unifies landmark reliability, viewpoint coverage, and covariance-propagated 6-DoF pose conditioning within offline global map selection.

\subsection{Regression-Based Visual Localization}\label{sec:regression-based}

Regression-based visual localization learns to predict camera poses or dense 3D scene coordinates directly from query images, avoiding explicit descriptor matching. Absolute pose regression (APR) methods such as PoseNet \cite{posenet} regress 6-DoF poses end-to-end, while Marepo \cite{marepo} conditions pose regression on scene-specific map representations using a scene-agnostic regressor. Scene coordinate regression (SCR) instead predicts pixel-wise 3D scene coordinates followed by geometric pose estimation: DSAC* \cite{dsacstar} couples coordinate regression with differentiable RANSAC, ACE \cite{ace} accelerates mapping via lightweight coordinate encoding, NeuMap \cite{neumap} encodes scenes into compact latent codes, and GLACE \cite{glace} integrates global and local feature encodings to scale to larger environments. Although learned scene representations can be compact, regression-based approaches generally require scene-specific training or learned map encodings, whereas our approach extracts an explicit landmark map directly from a prebuilt Gaussian scene without scene-specific network training.

\subsection{Rendering- and Gaussian-Based Visual Localization}\label{sec:rendering-based}

Prior to Gaussian splatting, renderable 3D scene representations were already explored for visual relocalization. Mesh-based approaches such as MeshLoc \cite{meshloc} localize queries against rendered views of textured 3D meshes, while NeRF-based methods either optimize poses by aligning rendered images or features (e.g., iNeRF \cite{inerf} and NeFeS \cite{nefes}) or match radiance-field features followed by rendering-based refinement (e.g., NeRFMatch \cite{nerfmatch} and PNeRFLoc \cite{pnerfloc}).

3DGS \cite{gs3d} enables fast photorealistic rendering with explicit primitives and has been widely adopted in robotic SLAM and mapping \cite{radiance_slam_survey,lod_gs}. Subsequent works improve scene compactness through structured anchors \cite{scaffoldgs}, strengthen surface geometry via mesh alignment, planar primitives, or opacity fields \cite{sugar,gs2d,gof,matcha}, and accelerate reconstruction from unordered images \cite{cf3dgs,i3dgs}. Existing Gaussian-based localizers build upon these representations via two main strategies, often combined in a two-stage pipeline.

\begin{figure*}[t]
\centering
\includegraphics[width=0.953\widefigurewidth]{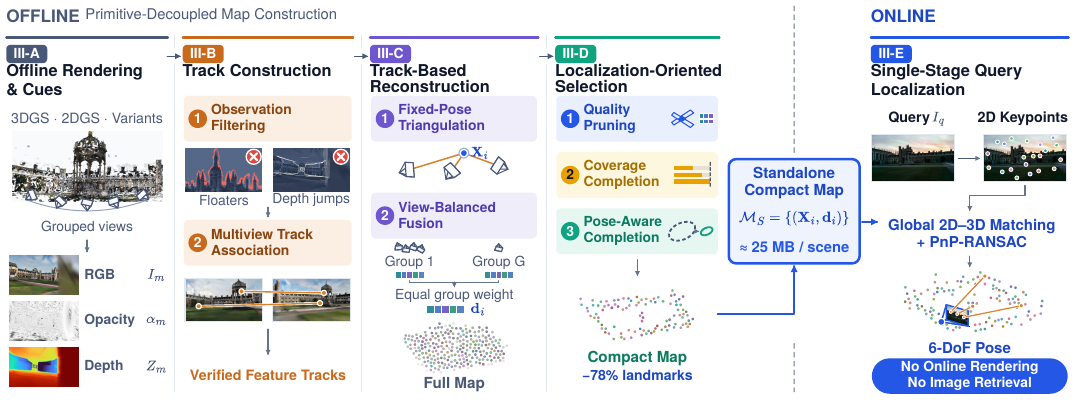}
\caption{System overview on Great Court. Offline, grouped RGB, opacity, and depth renderings support observation filtering and multiview track association, fixed-pose triangulation with equal-weight group descriptor fusion, and three-stage selection into a standalone Compact coordinate--descriptor map. Online, global 2D--3D matching and PnP-RANSAC estimate the 6-DoF pose without online rendering or image retrieval.}
\label{fig:overview}
\end{figure*}

The first strategy uses rendering for iterative pose refinement or reference-view augmentation. GSLoc \cite{gsloc} aligns query images photometrically, GS-CPR \cite{gscpr} refines poses using rendered RGB-D, and UGS-Loc \cite{ugsloc} and LSGS-Loc \cite{lsgs_loc} model uncertainty or mask unreliable regions during refinement. Alternatively, SplatHLoc \cite{splathloc} renders query-adaptive reference views for hierarchical matching, while LEGS \cite{legs} generates additional training views to augment regression localizers. Relying on online rendering or iterative refinement increases query latency and requires runtime access to the Gaussian scene.

The second strategy binds descriptors to Gaussian primitives for direct matching: SplatLoc \cite{splatloc}, GSplatLoc \cite{gsplatloc}, GSVisLoc \cite{gsvisloc}, and LiteLoc \cite{liteloc} encode or compress primitive feature fields; STDLoc \cite{stdloc} pairs anchors with a scene-specific detector before dense refinement; ULF-Loc \cite{ulfloc} fuses multiview keypoints without feature-field training; and SplitGS-Loc \cite{splitgsloc} splits ambiguous Gaussians. However, tying landmarks to primitive centers or rendered-depth back-projections preserves the geometric discrepancy between rendering primitives and detected 2D image features. AnyGSLoc instead reconstructs \emph{primitive-decoupled} landmarks offline via verified multiview track triangulation for single-stage localization.

\section{Method}\label{sec:method}

AnyGSLoc converts a prebuilt Gaussian scene \(\mathcal G\) into a compact map for single-stage visual localization (\hyperref[fig:overview]{Fig.~\ref*{fig:overview}}):
\[
\mathcal G\to\{\mathcal O_m\}_{m=1}^M\to
\mathcal M_{\mathrm{full}}\to\mathcal M_S\xrightarrow{(I_q,\mathbf K_q)}
(\hat{\mathbf R}_q,\hat{\mathbf t}_q).
\]
Offline, we render \(M\) calibrated views and filter rendering artifacts to obtain reliable 2D observations \(\mathcal O_m\) (\hyperref[sec:reference-views]{Secs.~\ref*{sec:reference-views}}--\hyperref[sec:tracks]{\ref*{sec:tracks}}). Linking matched observations across views forms verified feature tracks, which yield the primitive-decoupled candidate map \(\mathcal M_{\mathrm{full}}=\{(\mathbf X_i,\mathbf d_i,\boldsymbol\Sigma_i)\}_{i=1}^N\) of 3D positions, view-balanced unit descriptors, and spatial covariances (\hyperref[sec:reconstruction]{Sec.~\ref*{sec:reconstruction}}). Landmark selection retains a subset \(\mathcal M_S\) that preserves reliability, view coverage, and 6-DoF pose information (\hyperref[sec:selection]{Sec.~\ref*{sec:selection}}). Online, a query image \(I_q\) with intrinsics \(\mathbf K_q\) is localized directly against \(\mathcal M_S\) without Gaussian rendering (\hyperref[sec:query]{Sec.~\ref*{sec:query}}). Throughout offline construction, rendered opacity and depth only filter detections or propose search neighborhoods, while landmark coordinates always come from ray triangulation.

\subsection{Offline Rendering and Landmark Representation}\label{sec:reference-views}

Given \(\mathcal G\), we render RGB images \(I_m\), accumulated opacities \(\alpha_m=\sum_j T_j\alpha_j\), and opacity-normalized expected depths \(Z_m=(\sum_j T_j\alpha_j z_j)/\alpha_m\) at \(M\) cameras with intrinsics \(\mathbf K_m\) and world-to-camera poses \((\mathbf R_m,\mathbf t_m)\), where \(T_j\), \(\alpha_j\), and \(z_j\) denote the transmittance, ray opacity, and camera-frame depth of primitive \(j\). We refer to these offline mapping views as \emph{reference views}. The reference intrinsics and poses are supplied as offline rendering viewpoints, which could also be sampled via offline viewpoint planning. In all experiments, we use the standard mapping-camera trajectory for fair comparison with previous localizers without accessing original RGB images. Because RGB, opacity, and expected depth are provided directly by Gaussian rasterizers, this formulation does not depend on the Gaussian parameterization. Moreover, because the reference poses are known directly in the scene frame, camera poses need no further optimization and each feature track can be triangulated independently without bundle adjustment.

Uneven sampling along mapping trajectories can bias descriptor aggregation and coverage statistics toward densely observed viewpoints. We therefore select \(G\) representative viewpoints by farthest-point sampling (FPS) in a normalized camera position--direction space, incorporating viewing direction because nearby cameras can face different scene structures. Assigning each view to its nearest representative partitions the views into \(G\) viewpoint groups \(\{\mathcal C_g\}_{g=1}^G\).

A feature track links detections of one scene point across views and defines a candidate landmark with position \(\mathbf X_i\in\mathbb R^3\) and unit descriptor \(\mathbf d_i\in\mathbb R^{D_f}\). For a selected subset \(S\), the deployed map in \eqref{eq:map} stores only these quantities:

\begin{equation}
\label{eq:map}
\mathcal M_S=\{(\mathbf X_i,\mathbf d_i)\mid i\in S\},
\qquad S\subseteq\{1,\ldots,N\}.
\end{equation}

\begin{figure*}[t]
\centering
\includegraphics[width=0.973\widefigurewidth]{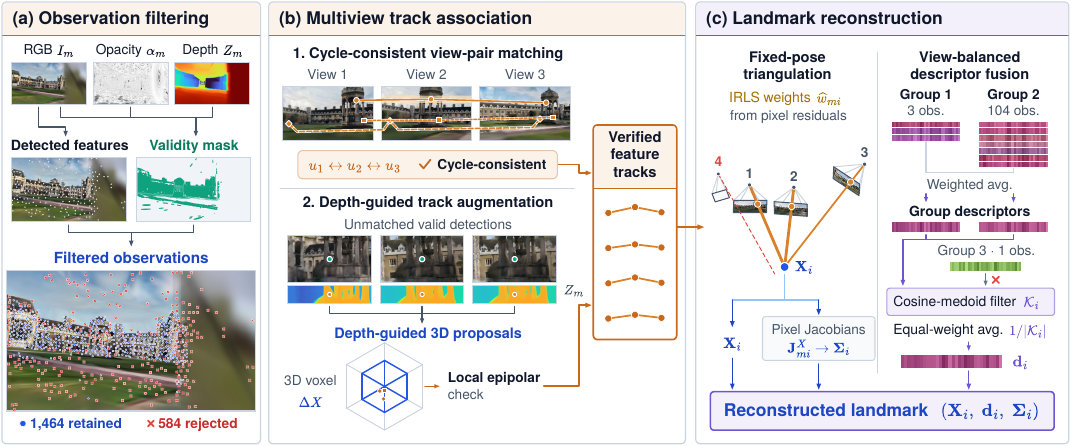}
\caption{Track construction and landmark reconstruction. (a)~Rendered RGB, opacity, and depth define a validity mask over detected features to retain 1,464 filtered observations and reject 584 artifacts. (b)~Cycle-consistent three-view matches and depth-guided 3D proposals from unmatched valid detections in local voxels with epipolar checks form verified feature tracks. (c)~IRLS ray weights, propagated pixel-to-landmark covariance, and equal-weight cosine-medoid group fusion over PCA-colored group descriptors recover each 3D landmark, fused descriptor, and covariance estimate.}
\label{fig:reconstruction}
\end{figure*}

The offline candidate map \(\mathcal M_{\mathrm{full}}\) includes all \(N\) landmarks and retains \(\boldsymbol\Sigma_i\) for selection. A deployed Full map stores coordinates and descriptors for all candidates, while Compact stores the selected subset. When original mapping images are available, the Hybrid variant (AnyGSLoc+) combines rendered and real-image detections at shared reference poses before track construction and selection.

\subsection{Multiview Track Construction}\label{sec:tracks}

\textbf{Observation filtering.} An off-the-shelf local feature extractor detects keypoints and unit descriptors \(o_{mk}=(\mathbf u_{mk},\mathbf d_{mk},s_{mk})\) from \(I_m\), comprising image coordinates, descriptors, and detector scores. Local detectors respond to rendering artifacts as well as to real scene corners. We remove such detections before matching rather than relying on post-matching checks alone. Because track construction chains pairwise matches across views, even one false match on an artifact can merge two distinct scene structures into one track before geometric verification.

A rendered pixel yields a reliable keypoint only when one opaque, continuous, textured surface dominates its ray, which Gaussian renderings violate in three ways. First, in sky, distant background, and sparsely observed regions, a few semi-transparent Gaussians can reproduce training colors without forming a surface, leaving accumulated opacity \(\alpha_m\) low and expected depth \(Z_m\) unstable. Second, at occlusion boundaries and isolated foreground floaters, alpha compositing mixes foreground and background depths, placing \(Z_m\) between the two surfaces and creating sharp depth jumps across adjacent pixels. High-contrast occlusion contours attract strong detector responses whose apparent positions drift across views with parallax, and motion components along the epipolar line can still pass pairwise epipolar checks. Third, large Gaussians in under-reconstructed regions blur fine detail, yielding poorly localized keypoints with ambiguous descriptors.

Each failure mode leaves a direct trace in the rendered opacity, depth, or RGB channels produced during rasterization. We retain a detection only if it satisfies \eqref{eq:observation-filtering} (\hyperref[fig:reconstruction]{Fig.~\ref*{fig:reconstruction}(a)}):

\begin{equation}
\label{eq:observation-filtering}
\begin{aligned}
\alpha_m(\mathbf u_{mk})&\geq\tau_\alpha,\qquad Z_m(\mathbf u_{mk})>0,\\
\Delta Z_m(\mathbf u_{mk})&\leq\tau_Z\widetilde Z_m,\qquad
\mathbf u_{mk}\in\Omega_m^{\mathrm{str}},
\end{aligned}
\end{equation}

where \(\widetilde Z_m\) is the median positive depth of view \(m\) and \(\Delta Z_m\) is the maximum absolute depth difference to the four adjacent pixels. The opacity check rejects floaters and weak background surfaces, while the depth-jump check rejects blended occlusion edges and foreground floaters. Dividing \(\Delta Z_m\) by \(\widetilde Z_m\) makes one relative threshold \(\tau_Z\) invariant to scene scale across indoor rooms and outdoor facades. Finally, the support region \(\Omega_m^{\mathrm{str}}\) keeps pixels with sufficient intensity gradient or local variation away from image borders, removing detections in over-smoothed regions. We use permissive thresholds so the filter removes clear rendering artifacts while leaving subtle cases to multiview geometric verification and reliability scoring. The retained detections form \(\mathcal O_m\).

\textbf{Multiview track association.} To avoid exhaustive matching, a sparse view graph connects cameras with sufficient baseline for parallax and compatible viewing directions for descriptor matching. Within each pair, known epipolar geometry restricts the descriptor candidates. We retain reciprocal matches that satisfy minimum cosine similarity and descriptor margin thresholds in both directions (\hyperref[fig:reconstruction]{Fig.~\ref*{fig:reconstruction}(b)}). For an accepted pair \((o,o')\in\mathcal O_m\times\mathcal O_{m'}\), the match confidence \eqref{eq:match-confidence} combines appearance, geometry, and detection strength multiplicatively:

\begin{equation}
\label{eq:match-confidence}
\gamma_{oo'}=\rho_{oo'}\exp\!\left(
-\frac{(e_{oo'}^{\mathrm{epi}})^2}{2\sigma_e^2}
\right)\sqrt{s_o s_{o'}},
\end{equation}

where \(\rho_{oo'}\) is descriptor cosine similarity, \(e_{oo'}^{\mathrm{epi}}\) is the symmetric epipolar residual with scale \(\sigma_e\), and \(s_o,s_{o'}\) are detector scores. We initialize tracks from cycle-consistent three-view matches and extend them with the remaining matches in descending confidence order, allowing chains across sparsely connected views. Each track retains at most one observation per view and spans at least three views. To recover valid associations between trajectory segments not linked in the sparse view graph, unmatched filtered detections are back-projected with \(Z_m\) into spatial voxels for local reciprocal matching and epipolar verification across at least three views. Rendered depth only proposes candidate neighborhoods, whereas landmark coordinates are still recovered by multiview ray triangulation.

\begin{figure*}[t]
\centering
\includegraphics[width=\widefigurewidth]{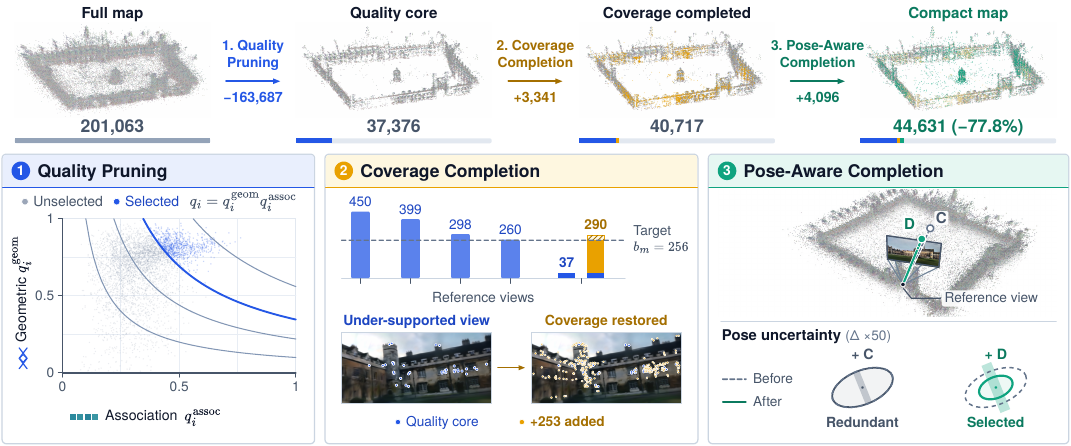}
\caption{Landmark selection on the Render-only Great Court map, showing (1)~joint geometric versus association reliability, (2)~per-view distinct support relative to the target view budget (256), and (3)~candidate rays C and D with pose-uncertainty ellipses (semi-axis change magnified \(50\times\)). The final Compact map excludes 182 redundant landmarks pruned after Pose-Aware Completion.}
\label{fig:selection}
\end{figure*}

\subsection{Track-Based Landmark Reconstruction}\label{sec:reconstruction}

\textbf{Fixed-pose triangulation.} For a verified track \(i\), let \(\mathcal W_i\) be its views and \((\mathbf u_{mi},\mathbf d_{mi},s_{mi})\) its observation in view \(m\). We set \(\gamma_{mi}\) to the highest incident match confidence for primary tracks and to the detector score for augmented tracks. We triangulate using a bounded high-confidence subset \(\mathcal V_i\subseteq\mathcal W_i\) (\hyperref[fig:reconstruction]{Fig.~\ref*{fig:reconstruction}(c)}). The camera center is \(\mathbf C_m=-\mathbf R_m^{\mathsf T}\mathbf t_m\) and the unit ray \(\mathbf r_{mi}\) points along \(\mathbf R_m^{\mathsf T}\mathbf K_m^{-1}[\mathbf u_{mi}^{\mathsf T},1]^{\mathsf T}\). With \(\mathbf P_{mi}=\mathbf I_3-\mathbf r_{mi}\mathbf r_{mi}^{\mathsf T}\), minimizing weighted squared ray distances \cite{yang2019reweighted} gives

\begin{equation}
\label{eq:triangulation}
\left(\sum_{m\in\mathcal V_i}w_{mi}\mathbf P_{mi}\right)\mathbf X_i
=\sum_{m\in\mathcal V_i}w_{mi}\mathbf P_{mi}\mathbf C_m.
\end{equation}

For fixed weights and nonparallel positively weighted rays, \eqref{eq:triangulation} gives the unique closed-form minimizer of a strictly convex quadratic. Because orthogonal ray distance grows linearly with depth for a fixed pixel error, we evaluate observation consistency in image space. Starting with unit-mean confidences \(\bar\gamma_{mi}\), we refine \eqref{eq:triangulation} via iteratively reweighted least squares (IRLS) based on pixel reprojection residuals \eqref{eq:robust-weights}:

\begin{equation}
\label{eq:robust-weights}
w_{mi}^{(t+1)}
=\frac{\bar\gamma_{mi}\,\mathbf 1[z_{mi}^{(t)}>0]\,\delta}
{\max\{\delta,\|\pi_m(\mathbf X_i^{(t)})-\mathbf u_{mi}\|_2\}}.
\end{equation}

Here, \(\pi_m\) projects into view \(m\), \(z_{mi}^{(t)}\) is the camera-frame depth, and \(\delta\) is a pixel threshold. The final weights \(\widehat w_{mi}\) and the projection Jacobians \(\mathbf J_{mi}^X=\left.\partial\pi_m/\partial\mathbf X\right|_{\mathbf X_i}\in\mathbb R^{2\times3}\) quantify spatial covariance \(\boldsymbol\Sigma_i\) through the local image-space model in \eqref{eq:landmark-uncertainty}.

\textbf{View-balanced descriptor fusion.} Learned descriptors vary with viewing direction, so a direct average over all track observations favors densely sampled trajectory segments. In \hyperref[fig:reconstruction]{Fig.~\ref*{fig:reconstruction}(c)}, for instance, one viewpoint group contains 104 observations while another contains three. To equalize directional contributions, we first compute a weighted unit descriptor \(\bar{\mathbf d}_{ig}\) within each occupied group, weighting each observation by the product of its detector score and track confidence, \(s_{mi}\gamma_{mi}\). We then retain the subset \(\mathcal K_i\) of occupied groups closest to the cosine medoid of the group descriptors, removing groups affected by partial occlusion or residual rendering artifacts. The retained groups contribute equally to \(\mathbf d_i\) in \eqref{eq:descriptor-fusion}:

\begin{equation}
\label{eq:descriptor-fusion}
\begin{aligned}
\bar{\mathbf d}_{ig}
&=\frac{\sum_{m\in\mathcal W_i\cap\mathcal C_g}s_{mi}\gamma_{mi}\mathbf d_{mi}}
{\bigl\|\sum_{m\in\mathcal W_i\cap\mathcal C_g}s_{mi}\gamma_{mi}\mathbf d_{mi}\bigr\|_2},
\\[2pt]
\mathbf d_i
&=\frac{\sum_{g\in\mathcal K_i}\bar{\mathbf d}_{ig}}
{\bigl\|\sum_{g\in\mathcal K_i}\bar{\mathbf d}_{ig}\bigr\|_2}.
\end{aligned}
\end{equation}

\subsection{Localization-Oriented Landmark Selection}\label{sec:selection}

Reliable PnP-RANSAC pose estimation requires sufficient correspondences across views and constraints spanning all six pose degrees of freedom. Selecting landmarks by individual reliability alone often leaves sparsely observed views under-supported and retains geometrically redundant points along dominant facades. Because jointly optimizing reliability, view coverage, and 6-DoF pose conditioning over all candidates mixes disparate scales and is expensive at full-map scale, we decompose selection into three sequential stages evaluated across the offline reference views (\hyperref[fig:selection]{Fig.~\ref*{fig:selection}}). Quality Pruning initializes a clean, high-precision core, Coverage Completion restores support in under-observed views, and Pose-Aware Completion adds complementary constraints along weakly conditioned pose directions.

\textbf{Quality Pruning.} We score each landmark by \(q_i=q_i^{\mathrm{geom}}q_i^{\mathrm{assoc}}\), combining geometric consistency and association reliability, with

\begin{equation}
\label{eq:reliability}
q_i^{\mathrm{geom}}=\exp\!\left(-\frac{\bar e_i}{\tau_e}\right)
\min\!\left\{\frac{\theta_i}{\tau_\theta},1\right\},
\end{equation}

where \(\bar e_i\) is the median valid reprojection error over \(\mathcal V_i\), \(\theta_i\) is the 75th-percentile pairwise ray angle among its robust inlier observations, and \(\tau_e\) and \(\tau_\theta\) control their respective scales. The ray-angle factor penalizes narrow-baseline tracks that fit image pixels well despite uncertain depth. For pairwise-matched tracks, association reliability \eqref{eq:association-reliability} combines mean match confidence \(\mu_i\), descriptor consistency \(c_i\), and the number \(g_i\) of viewpoint groups \(\mathcal C_g\) in \(\mathcal W_i\):

\begin{equation}
\label{eq:association-reliability}
q_i^{\mathrm{assoc}}
=\left(\mu_i c_i\min\left\{\frac{g_i}{3},1\right\}\right)^{1/3}.
\end{equation}

Here, \(c_i\) measures how consistently the track's observation descriptors agree across views, computed as their mean cosine similarity to the track's normalized mean descriptor. All factors in \(q_i^{\mathrm{geom}}\) and \(q_i^{\mathrm{assoc}}\) lie in \([0,1]\) without tuned relative weights; the viewpoint contribution saturates at three distinct groups, and depth-guided tracks use \(q_i^{\mathrm{assoc}}=c_i\).

Because primary, depth-augmented, and (in Hybrid mode) real-image tracks are constructed separately, multiple candidate landmarks can share the same 2D keypoint in view \(m\). Since each 2D detection can form at most one correspondence during online matching, we prevent double counting by finding a one-to-one pairing between selected landmarks \(S\) and detections in view \(m\) via maximum-cardinality bipartite matching. This yields the effective support subset \(\mathcal A_m(S)\subseteq S\) of size \(n_m(S)=|\mathcal A_m(S)|\). Quality Pruning then adds landmarks in descending \(q_i\) order until 90\% of reference views (the 10th percentile of \(\{n_m(S)\}_{m=1}^M\)) reach the target correspondence count or candidates are exhausted, forming the quality core.

\textbf{Coverage Completion.} Quality Pruning can leave sparse views under-supported. Objective \eqref{eq:coverage} rewards extra one-to-one correspondences up to each view's target:

\begin{equation}
\label{eq:coverage}
F_{\mathrm{cov}}(S)
=\sum_{m=1}^{M}\omega_m\min\{n_m(S),b_m\},
\end{equation}

where \(b_m\) is the target capped by the available support in view \(m\). For each view \(m\in\mathcal C_g\), the group weight \(\omega_m=(M/(G\,|\mathcal C_g|))^{1/2}\) reduces viewpoint-sampling bias. We greedily add the landmark with the largest positive coverage gain until no positive gain remains.

\textbf{Pose-Aware Completion.} Correspondence counts alone do not indicate how well the selected landmarks constrain each pose direction. Matches clustered on one distant facade, for example, constrain translation along the viewing axis only weakly. Moreover, narrow-baseline tracks can exhibit small pixel residuals yet large depth uncertainty. Using the final weights \(\widehat w_{mi}\) from \eqref{eq:robust-weights}, pixel-space linearization gives the landmark covariance \eqref{eq:landmark-uncertainty}:

\begin{equation}
\label{eq:landmark-uncertainty}
\boldsymbol\Sigma_i
=\widehat{\sigma}_i^2
\left(
\sum_{m\in\mathcal V_i}
\widehat w_{mi}(\mathbf J_{mi}^X)^{\mathsf T}\mathbf J_{mi}^X
\right)^{-1}.
\end{equation}

We estimate \(\widehat{\sigma}_i^2\) from the median squared pixel residual over positive-depth observations. Propagating \(\boldsymbol\Sigma_i\) to image space yields the observation uncertainty \(\mathbf U_{mi}\) and its 6-DoF pose-information contribution \(\mathbf H_{mi}\) in \eqref{eq:image-and-pose-information}:

\begin{equation}
\label{eq:image-and-pose-information}
\begin{aligned}
\mathbf U_{mi}&=\sigma_{\mathrm{pix}}^2\mathbf I_2+
\mathbf J_{mi}^X\boldsymbol\Sigma_i(\mathbf J_{mi}^X)^{\mathsf T},\\
\mathbf H_{mi}&=\eta_{mi}(\widetilde{\mathbf J}_{mi}^{\xi})^{\mathsf T}
\mathbf U_{mi}^{-1}\widetilde{\mathbf J}_{mi}^{\xi}.
\end{aligned}
\end{equation}

Here, \(\sigma_{\mathrm{pix}}\) is the pixel noise scale. The pose-projection Jacobian uses a camera-frame left \(\mathrm{SE}(3)\) perturbation with translation first. Scaling its columns by localization tolerances yields \(\widetilde{\mathbf J}_{mi}^{\xi}\), placing translation and rotation on comparable scales. The quality weight \(\eta_{mi}=\tfrac12 q_i(1+\bar s_{mi})\) modulates each contribution by landmark reliability and normalized detector strength \(\bar s_{mi}\in[0,1]\). Weighting by \(\mathbf U_{mi}^{-1}\) downweights uncertain landmark directions. We accumulate the contributions of the one-to-one support in each view with \eqref{eq:accumulated-information}:

\begin{equation}
\label{eq:accumulated-information}
\mathbf H_m(S)=\lambda\mathbf I_6
+\sum_{i\in\mathcal A_m(S)}\mathbf H_{mi},
\end{equation}

where \(\lambda>0\) ensures \(\mathbf H_m(S)\succ0\). Augmenting paths preserve previously matched landmarks when increasing the matching cardinality. Let \(\mathcal W_i^+(S)\) be the views where candidate \(i\) adds a one-to-one correspondence; its selection gain is

\begin{equation}
\label{eq:selection-gain}
\begin{aligned}
G_i(S)=\sum_{m\in\mathcal W_i^+(S)}
\big[&
\log\det\big(\mathbf H_m(S)+\mathbf H_{mi}\big)\\
&-\log\det \mathbf H_m(S)
+\beta h_{mi}(S)
\big].
\end{aligned}
\end{equation}

The log-determinant increment favors landmarks that strengthen weakly constrained pose directions. The term \(\beta h_{mi}(S)\) rewards newly covered image regions, camera-frame depth ranges, and 3D voxels in view \(m\). After Pose-Aware Completion, a final support-preserving pass removes Coverage-Completion landmarks rendered redundant by newly added pose landmarks.

Because matching cardinality, additive log-determinant information (\(\mathbf H_m(S)\succ0\), \(\mathbf H_{mi}\succeq0\)), and region occupancy are monotone submodular on matched subsets, \(F_{\mathrm{cov}}\) and \(G_i(S)\) exhibit diminishing returns as \(\mathcal W_i^+(S)\) shrinks, enabling exact lazy evaluation via cached upper bounds.

\subsection{Single-Stage Query Localization}\label{sec:query}

Given a query image with known intrinsics, the same local feature extractor detects keypoints and unit descriptors. We match each query descriptor to the highest-similarity map descriptor, retain the top correspondences, and estimate the pose with PnP-RANSAC (\hyperref[sec:implementation]{Sec.~\ref*{sec:implementation}}). All Gaussian-dependent processing is offline, requiring no scene-specific detector, reference-image retrieval, or rendering-based pose refinement.

\looseness=-1
The deployed map \(\mathcal M_S\) \eqref{eq:map} stores only landmark positions and descriptors, requiring \((3+D_f)|S|\) scalar values. Direct descriptor matching has a computational complexity of \(O(N_q|S|D_f)\), where \(N_q\) is the number of query features. Landmark selection thus reduces both map storage and the online matching workload.

\setlength{\textfloatsep}{4pt plus 1pt minus 1pt}
\setlength{\floatsep}{4pt plus 1pt minus 1pt}
\setcounter{dbltopnumber}{1}

\section{Experiments}\label{sec:experiments}

We evaluate localization accuracy, map storage, and query time on public benchmarks, followed by ablation studies of map construction and input representations. Real-world experiments evaluate cross-device localization and integration with monocular visual odometry.

\begin{table}[!t]
\centering
\caption{Localization on Cambridge Landmarks}
\label{tab:cambridge}
\begingroup
\fontsize{7.2}{8.6}\selectfont
\setlength{\tabcolsep}{1.0pt}
\renewcommand{\arraystretch}{1.05}
Median TE/RE (cm/\(^\circ\)). Lower is better.\par
\vspace{2pt}
\begin{tabular*}{\linewidth}{@{}l@{\extracolsep{\fill}}rrrrrr@{}}
\toprule
Method & Court & College & Hospital & Shop & Church & Average \\
\midrule
\multicolumn{7}{@{}l}{\textit{Feature matching}} \\
AS (SIFT)~\cite{active_search} & 24/0.13 & 13/0.22 & 20/0.36 & 4/0.21 & 8/0.25 & 14/0.23 \\
HLoc (SP+SG)~\cite{hloc} & 17.7/0.11 & \textbf{11.0}/0.20 & 15.1/0.31 & 4.2/0.20 & 7.0/0.22 & 11.0/0.21 \\
PixLoc~\cite{pixloc} & 30/0.1 & 14/0.2 & 16/0.3 & 5/0.2 & 10/0.3 & 15/0.2 \\
\midrule
\multicolumn{7}{@{}l}{\textit{Pose regression}} \\
DFNet~\cite{dfnet} & \textemdash{} & 73/2.37 & 200/2.98 & 67/2.21 & 137/4.02 & 119/2.90 \textsuperscript{\dag} \\
PMNet~\cite{pmnet} & \textemdash{} & 31/0.55 & 44/0.79 & 17/0.86 & 31/0.96 & 31/0.79 \textsuperscript{\dag} \\
\midrule
\multicolumn{7}{@{}l}{\textit{Scene-coordinate regression}} \\
DSAC*~\cite{dsacstar} & 33.0/0.21 & 17.9/0.31 & 21.1/0.40 & 5.2/0.24 & 15.4/0.51 & 18.5/0.33 \\
ACE (Poker)~\cite{ace} & 28/0.1 & 18/0.3 & 25/0.5 & 5/0.3 & 9/0.3 & 17/0.3 \\
NeuMap~\cite{neumap} & \textbf{6}/0.10 & 14/0.19 & 19/0.36 & 6/0.25 & 17/0.53 & 12/0.29 \\
GLACE~\cite{glace} & 19/0.1 & 19/0.3 & 17/0.4 & 4/0.2 & 9/0.3 & 14/0.3 \\
\midrule
\multicolumn{7}{@{}l}{\textit{NeRF / Gaussian scene methods}} \\
NeRFMatch~\cite{nerfmatch} & 19.6/0.09 & 12.5/0.23 & 20.9/0.38 & 8.4/0.40 & 10.9/0.35 & 14.5/0.29 \\
GSplatLoc~\cite{gsplatloc} & \textemdash{} & 31/0.49 & 16/0.68 & 4/0.34 & 14/0.42 & 16/0.48 \textsuperscript{\dag} \\
GSFFs-PR (tuned)~\cite{gsffspr} & \textemdash{} & 17/0.26 & 18/0.36 & 4/0.25 & 8/0.26 & 12/0.28 \textsuperscript{\dag\ddag} \\
STDLoc~\cite{stdloc} & 15.7/0.06 & 15.0/0.17 & 11.9/0.21 & 3.0/0.13 & 4.7/0.14 & 10.1/0.14 \\
ACE+GS-CPR~\cite{gscpr} & \textemdash{} & 20/0.29 & 21/0.40 & 5/0.24 & 13/0.40 & 15/0.33 \textsuperscript{\dag} \\
ULF-Loc~\cite{ulfloc} & 7.49/\textbf{0.04} & 17.03/0.19 & \textbf{10.26}/\textbf{0.19} & 2.83/0.14 & 3.65/\textbf{0.11} & 8.3/0.13 \\
SplitGS-Loc~\cite{splitgsloc} & 9.3/0.06 & 14.1/0.17 & 13.8/0.29 & 2.5/0.12 & 3.8/0.13 & 8.7/0.15 \\
GSVisLoc~\cite{gsvisloc} & \textemdash{} & 23/0.3 & 22/0.42 & 8/0.29 & 14/0.45 & 17/0.36 \textsuperscript{\dag} \\
\midrule
AnyGSLoc & 9.33/0.05 & 17.40/\textbf{0.16} & 10.57/\textbf{0.19} & \textbf{2.02}/\textbf{0.09} & 3.37/\textbf{0.11} & 8.54/\textbf{0.12} \\
AnyGSLoc+ & 9.22/\textbf{0.04} & 16.90/\textbf{0.16} & 10.33/\textbf{0.19} & 2.03/0.10 & \textbf{2.92}/\textbf{0.11} & \textbf{8.28}/\textbf{0.12} \\
\bottomrule
\end{tabular*}
\par\vspace{3pt}
\begin{minipage}{\linewidth}
\footnotesize\emph{Notes.} Scene medians are equally weighted, and published precision is retained. AnyGSLoc and AnyGSLoc+ use Render-only and Hybrid Compact maps. HLoc reports published SP+SG (local runs in \hyperref[tab:systems]{Table~\ref*{tab:systems}}). \textsuperscript{\dag}~Excludes Great Court (unbolded in Average). \textsuperscript{\ddag}~Recomputed from scene medians. \textemdash{}: unreported.\par
\end{minipage}
\endgroup
\end{table}

\begin{table*}[t]
\centering
\caption{Localization on Two Indoor Benchmarks: 7Scenes and 12Scenes}
\label{tab:indoor}
\begingroup
\fontsize{7.4}{8.8}\selectfont
\setlength{\tabcolsep}{1.5pt}
\renewcommand{\arraystretch}{1.03}
Median TE/RE (cm/\(^\circ\)). Lower is better.\par
\vspace{2pt}
\begin{tabular*}{\linewidth}{@{}l@{\extracolsep{\fill}}rrrrrrrr@{\hspace{10pt}}rrr@{}}
\toprule
& \multicolumn{8}{c}{\textbf{7Scenes}} & \multicolumn{3}{c}{\textbf{12Scenes}} \\
\cmidrule(lr){2-9}\cmidrule(lr){10-12}
Method & Chess & Fire & Heads & Office & Pumpkin & Kitchen & Stairs & Avg. & Apartments & Offices & All scenes \\
\midrule
\multicolumn{12}{@{}l}{\textit{Feature matching}} \\
AS (SIFT)~\cite{active_search} & 3/0.87 & 2/1.01 & 1/0.82 & 4/1.15 & 7/1.69 & 5/1.72 & 4/1.01 & 3.71/1.18 & \textemdash{} & \textemdash{} & \textemdash{} \\
HLoc (SP+SG)~\cite{hloc} & 2.39/0.84 & 2.29/0.91 & 1.13/0.77 & 3.14/0.92 & 4.92/1.30 & 4.22/1.39 & 5.05/1.41 & 3.31/1.08 & \textemdash{} & \textemdash{} & \textemdash{} \\
DVLAD+R2D2~\cite{densevlad,r2d2} & 2.56/0.88 & 2.21/0.86 & 0.98/0.75 & 3.48/1.00 & 4.79/1.28 & 4.21/1.44 & 4.60/1.27 & 3.26/1.07 & \textemdash{} & \textemdash{} & \textemdash{} \\
\midrule
\multicolumn{12}{@{}l}{\textit{Pose regression}} \\
PMNet~\cite{pmnet} & 3/1.26 & 4/1.76 & 2/1.68 & 6/1.69 & 7/1.96 & 8/2.23 & 11/2.97 & 6/1.93 & \textemdash{} & \textemdash{} & \textemdash{} \\
Marepo~\cite{marepo} & 1.9/0.83 & 2.3/0.92 & 2.1/1.24 & 2.9/0.93 & 2.5/0.88 & 2.9/0.98 & 5.9/1.48 & 2.9/1.04 & 1.97/1.07 & 2.13/1.00 & 2.1/1.04 \\
\midrule
\multicolumn{12}{@{}l}{\textit{Scene-coordinate regression}} \\
DSAC*~\cite{dsacstar} & 0.50/0.17 & 0.78/0.29 & 0.50/0.34 & 1.19/0.35 & 1.19/0.29 & 0.72/0.21 & 2.65/0.78 & 1.07/0.35 & \textemdash{} & \textemdash{} & 0.5/0.25 \\
ACE~\cite{ace} & 0.55/0.18 & 0.83/0.33 & 0.53/0.33 & 1.05/0.29 & 1.06/0.22 & 0.77/0.21 & 2.89/0.81 & 1.10/0.34 & 0.60/0.24 & 0.80/0.27 & 0.7/0.26 \\
GLACE~\cite{glace} & 0.6/0.18 & 0.9/0.34 & 0.6/0.34 & 1.1/0.29 & 0.9/0.23 & 0.8/0.20 & 3.2/0.93 & 1.2/0.36 & 0.57/0.25 & 0.72/0.26 & 0.7/0.25 \\
\midrule
\multicolumn{12}{@{}l}{\textit{NeRF / Gaussian scene methods}} \\
NeRFMatch~\cite{nerfmatch} & 0.95/0.30 & 1.11/0.41 & 1.34/0.92 & 3.09/0.87 & 2.21/0.60 & 1.03/0.28 & 9.26/1.74 & 2.71/0.73 & \textemdash{} & \textemdash{} & \textemdash{} \\
PNeRFLoc~\cite{pnerfloc} & 2/0.80 & 2/0.88 & 1/0.83 & 3/1.05 & 6/1.51 & 5/1.54 & 32/5.73 & 7.29/1.76 & 2.33/0.97 & 3.30/1.22\textsuperscript{\dag} & 2.8/1.08\textsuperscript{\dag} \\
SplatLoc~\cite{splatloc} & \textemdash{} & \textemdash{} & \textemdash{} & \textemdash{} & \textemdash{} & \textemdash{} & \textemdash{} & \textemdash{} & 1.13/0.48 & 1.32/0.52 & 1.2/0.50 \\
GSplatLoc~\cite{gsplatloc} & 0.39/0.13 & 0.91/0.29 & 0.94/0.50 & 1.41/0.32 & 1.41/0.26 & 1.32/0.29 & 3.44/0.82 & 1.40/0.37 & 1.08/0.24 & 1.64/0.28 & 1.4/0.26 \\
GSFFs-PR Feature~\cite{gsffspr} & 0.4/0.19 & 0.6/0.26 & 0.5/0.36 & 1.0/0.31 & 1.3/0.38 & 0.6/0.23 & 25.1/0.63 & 4.2/0.34 & 0.45/0.24 & 0.72/0.31 & 0.6/0.27 \\
ACE+GS-CPR~\cite{gscpr} & 0.5/0.15 & 0.6/0.25 & 0.4/0.28 & 0.9/0.26 & 1.0/0.23 & 0.7/0.17 & 1.4/0.42 & 0.8/0.25 & 0.48/0.21 & 0.60/0.22 & 0.5/0.21 \\
STDLoc~\cite{stdloc} & 0.46/0.15 & 0.57/0.24 & 0.45/0.26 & 0.86/0.24 & 0.93/0.21 & 0.63/0.19 & 1.42/0.41 & 0.76/0.24 & 0.34/0.17 & 0.45/0.18 & 0.4/0.18 \\
ULF-Loc~\cite{ulfloc} & 0.42/0.11 & \textbf{0.44}/\textbf{0.19} & 0.36/\textbf{0.21} & 0.73/0.20 & 0.92/0.18 & 0.65/0.13 & \textbf{1.38}/\textbf{0.36} & 0.7/\textbf{0.20} & 0.30/0.15 & 0.38/0.16 & 0.3/0.15 \\
SplitGS-Loc~\cite{splitgsloc} & 0.7/0.16 & 0.7/0.29 & 0.6/0.26 & 1.2/0.25 & 1.4/0.25 & 1.0/0.18 & 1.6/0.47 & 1.0/0.26 & \textemdash{} & \textemdash{} & \textemdash{} \\
GSVisLoc~\cite{gsvisloc} & 0.39/0.13 & 0.58/0.24 & 0.54/0.34 & 1.0/0.26 & 0.90/0.21 & 0.73/0.18 & 4.7/0.96 & 1.3/0.33 & \textemdash{} & \textemdash{} & \textemdash{} \\
\midrule
AnyGSLoc & \textbf{0.27}/\textbf{0.09} & 0.53/0.22 & \textbf{0.35}/0.22 & \textbf{0.60}/\textbf{0.17} & \textbf{0.69}/\textbf{0.17} & \textbf{0.41}/\textbf{0.11} & 1.61/0.48 & \textbf{0.64}/0.21 & \textbf{0.21}/\textbf{0.10} & \textbf{0.31}/\textbf{0.13} & \textbf{0.26}/\textbf{0.11} \\
\bottomrule
\end{tabular*}
\par\vspace{3pt}
\begin{minipage}{\linewidth}
\footnotesize\emph{Notes.} 7Scenes (7 scenes) and 12Scenes (12 scenes, grouped into 6 Apartments and 6 Offices) are two separate indoor benchmarks evaluated against SfM pseudo-ground truth. AnyGSLoc uses Render-only Compact maps. Averages weight scenes equally, and published protocols and precision are retained. SplitGS-Loc excludes optional GS-CPR refinement. \textsuperscript{\dag}~Covers five offices and eleven scenes in total. \textemdash{}: unreported.\par
\end{minipage}
\endgroup
\end{table*}

\subsection{Experimental Setup}\label{sec:setup}

\subsubsection{Datasets}\label{sec:datasets}

Cambridge Landmarks \cite{posenet}, 7Scenes \cite{seven_scenes}, and 12Scenes \cite{twelve_scenes} provide 24,700 queries across five outdoor and nineteen indoor scenes. For Cambridge Landmarks, we use the original ground-truth poses~\cite{posenet}. For 7Scenes and 12Scenes, we use the SfM-based pseudo-ground-truth poses provided by Brachmann et al.~\cite{pseudo_gt}. Our five-scene outdoor benchmark separates scanner and smartphone acquisitions for cross-device and cross-session evaluation (\hyperref[sec:dataset-gt]{Sec.~\ref*{sec:dataset-gt}}).

\subsubsection{Baselines and Evaluation Metrics}\label{sec:metrics}

\looseness=-1
We compare with feature matching (HLoc \cite{hloc}, PixLoc \cite{pixloc}), absolute pose regression (DFNet \cite{dfnet}, PMNet \cite{pmnet}, Marepo \cite{marepo}), scene-coordinate regression (DSAC* \cite{dsacstar}, ACE \cite{ace}, GLACE \cite{glace}), and NeRF/3DGS localization (SplatLoc \cite{splatloc}, STDLoc \cite{stdloc}, ULF-Loc \cite{ulfloc}, SplitGS-Loc \cite{splitgsloc}). \hyperref[tab:cambridge]{Tables~\ref*{tab:cambridge}} and~\hyperref[tab:indoor]{\ref*{tab:indoor}} report published results under each method's original evaluation protocol. However, previous studies rarely report tail errors (mean and P95 TE), map storage, and end-to-end query latency on unified hardware---metrics critical for robotic deployment---and some official repositories (e.g., STDLoc) include post-publication optimizations. We therefore re-evaluate the official implementations of HLoc (SuperPoint+SuperGlue), STDLoc, and ULF-Loc on identical Cambridge Landmarks queries and the same workstation in \hyperref[tab:systems]{Table~\ref*{tab:systems}} for a fair system-level comparison.

Translation error (TE) is the distance between estimated and ground-truth camera centers, and rotation error (RE) is the angular difference between orientations. We report median and mean TE/RE, 95th-percentile translation error (P95 TE) where applicable, and recall at 5~cm/5\(^\circ\) (R5) and 15~cm/5\(^\circ\) (R15). Map storage includes all scene-specific localization data (including retrieval databases where applicable), and query time covers all online stages through the reported pose. All accuracy, storage, and per-scene mean query-time metrics are averaged equally across scenes.

\subsubsection{Implementation Details}\label{sec:implementation}

Unless stated otherwise, AnyGSLoc uses Render-only Compact maps built from vanilla 3DGS on Cambridge and 2DGS indoors, while i3DGS~\cite{i3dgs} uses 1,000 standard refinement steps. All ablation and system comparisons render from the original mapping intrinsics and poses and fix query settings per scene. We instantiate the local feature extractor with frozen SuperPoint~\cite{superpoint} (256-dimensional descriptors, up to 2,048 detections per view); Real-only uses original mapping images without render filtering or depth augmentation, while Hybrid (AnyGSLoc+) splits the 2,048-detection budget equally between rendered and real views.

We use \(G=8\) viewpoint groups for FPS, observation-filtering thresholds \(\tau_\alpha=0.05\) and \(\tau_Z=0.08\) (plus ray-depth distortion filtering \cite{gs2d} when available), triangulation parameters \(\delta=\tau_e=2\)~px, \(\tau_\theta=1^\circ\), and \(|\mathcal V_i|\leq32\), and selection parameters \(b_m=256\), \(\lambda=10^{-4}\), \(\beta=0.05\), and \(\sigma_{\mathrm{pix}}=2\)~px with R5 pose tolerances (0.05~m and \(5^\circ\)). Remaining view-graph, spatial-binning, and stopping heuristics are fixed across all scenes and will be released with our code. At query time, we retain the top 65\% of descriptor matches (at least 256 when available) and estimate pose with PoseLib PnP-RANSAC. All runtimes are measured on one desktop (Intel Core i9-12900KF CPU, NVIDIA RTX~3090 GPU), where AnyGSLoc uses the GPU only for lightweight SuperPoint extraction and inner-product matching while solving PnP-RANSAC on the CPU, whereas the baselines additionally require GPU-intensive neural matching or iterative Gaussian rendering.

\subsection{Benchmark Localization Results}\label{sec:benchmark-results}

\begin{table*}[t]
\centering
\caption{System-Level Localization Accuracy and Efficiency on Cambridge Landmarks}
\label{tab:systems}
\begingroup
\footnotesize
\setlength{\tabcolsep}{2.5pt}
\renewcommand{\arraystretch}{1.18}
\begin{tabular*}{\linewidth}{@{}l@{\extracolsep{\fill}}ccclrrrrrr@{}}
\toprule
Method & \makecell[c]{Original\\RGB} & \makecell[c]{Semantic\\mask} & \makecell[c]{Pose\\output} & \makecell[c]{Map\\representation} & \makecell[c]{Median TE/RE \(\downarrow\)\\(cm/\(^\circ\))} & \makecell[c]{Mean TE/RE \(\downarrow\)\\(cm/\(^\circ\))} & \makecell[c]{P95 TE \(\downarrow\)\\(cm)} & \makecell[c]{R5 \(\uparrow\)\\(\%)} & \makecell[c]{Map/scene \(\downarrow\)\\(MB)} & \makecell[c]{Query time \(\downarrow\)\\(ms)} \\
\midrule
\multirow{2}{*}{STDLoc~\cite{stdloc}} & \multirow{2}{*}{\(\checkmark\)} & \multirow{2}{*}{\(\checkmark\)} & Initial & \multirow{2}{*}{\makecell[l]{Feature\\Gaussians}} & 11.225 / 0.193 & 75.060 / 1.078 & 88.896 & 25.93 & \multirow{2}{*}{450.26} & 343.39 \\
 &  &  & Refined &  & 8.884 / 0.137 & 311.154 / 1.384 & 76.145 & 37.43 &  & 518.01 \\
\midrule
\multirow{2}{*}{ULF-Loc~\cite{ulfloc}} & \multirow{2}{*}{\(\checkmark\)} & \multirow{2}{*}{\(\checkmark\)} & Initial & Gaussian landmarks & 12.191 / 0.199 & 174.099 / 2.638 & 1356.747 & 21.78 & \multirow{2}{*}{103.93} & 549.35 \\
 &  &  & Refined & RGB Gaussians & 8.375 / 0.133 & 150.339 / 2.415 & 1233.953 & 40.22 &  & 1574.00 \\
\midrule
HLoc (real)~\cite{hloc} & \(\checkmark\) & \multirow{2}{*}{\(\times\)} & \multirow{2}{*}{Final} & \multirow{2}{*}{\makecell[l]{SfM + reference\\features}} & 10.790 / 0.208 & 20.727 / 0.310 & 73.048 & 26.10 & 1150.38 & 1654.83 \\
HLoc (render)~\cite{hloc} & \(\times\) &  &  &  & 26.236 / 0.230 & 32.274 / 0.317 & 75.492 & 3.22 & 1114.28 & 868.31 \\
\midrule
AnyGSLoc & \(\times\) & \(\times\) & \multirow{2}{*}{Single-stage} & \multirow{2}{*}{\makecell[l]{Track\\landmarks}} & 8.537 / 0.121 & 19.740 / 0.238 & \textbf{45.691} & 44.25 & \textbf{25.35} & 74.19 \\
AnyGSLoc+ & \(\checkmark\) & \(\times\) &  &  & \textbf{8.282} / \textbf{0.119} & \textbf{15.689} / \textbf{0.212} & 51.965 & \textbf{45.40} & 32.79 & \textbf{61.01} \\
\bottomrule
\end{tabular*}
\par\vspace{3pt}
\begin{minipage}{\linewidth}
\footnotesize\emph{Notes.} All methods use identical queries; AnyGSLoc variants use Compact maps. \(\checkmark\)/\(\times\): used/unused during mapping. HLoc uses SuperPoint+SuperGlue with global retrieval features; all others perform direct 2D--3D matching. Times cover all online stages; storage and time average equally across five scenes.\par
\end{minipage}
\endgroup
\end{table*}

\begin{figure}[!b]
\centering
\includegraphics[width=\linewidth]{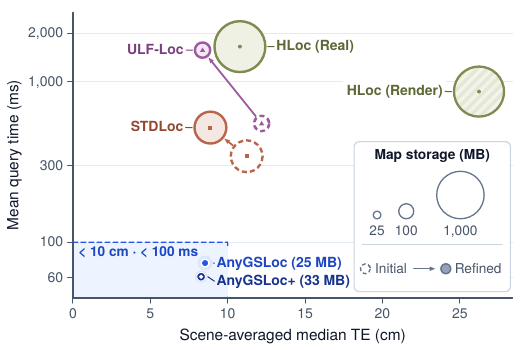}
\caption{Accuracy, query latency, and map storage across 1,918 Cambridge Landmarks queries (\hyperref[tab:systems]{Table~\ref*{tab:systems}}). Bubble area scales with mean map storage per scene, with hatched fill for rendered-reference HLoc.}
\label{fig:efficiency}
\end{figure}

\subsubsection{Public Benchmark Accuracy}\label{sec:public-results}

Across all three public benchmarks (\hyperref[tab:cambridge]{Tables~\ref*{tab:cambridge}} and~\hyperref[tab:indoor]{\ref*{tab:indoor}}), Render-only Compact achieves scene-averaged median TE/RE of 8.54~cm/0.12\(^\circ\) on Cambridge Landmarks, 0.64~cm/0.21\(^\circ\) on 7Scenes, and 0.26~cm/0.11\(^\circ\) on 12Scenes without query-time rendering or original mapping images. It achieves the lowest median translation error among published baselines on both indoor benchmarks, and outperforms HLoc, STDLoc, and SplitGS-Loc on Cambridge Landmarks while surpassing ULF-Loc in rotation error (0.12\(^\circ\) vs.\ 0.13\(^\circ\)); incorporating original mapping images in AnyGSLoc+ further reduces the Cambridge average to 8.28~cm/0.12\(^\circ\), achieving the best overall median accuracy.

\subsubsection{System-Level Accuracy and Efficiency}\label{sec:system-results}

\begin{figure}[!t]
\centering
\includegraphics[width=\linewidth]{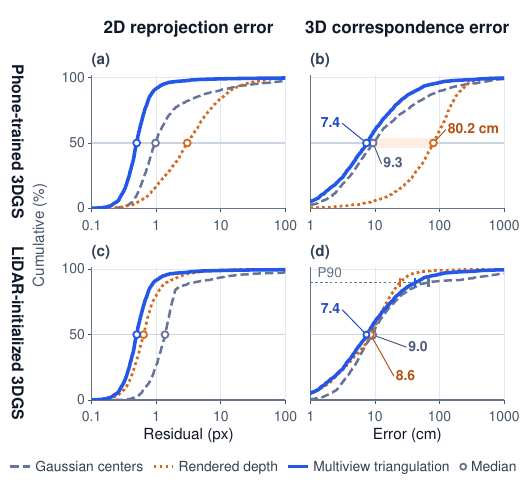}
\caption{Temple Gate landmark errors on 1,461 shared tracks for (a,b) phone-trained 3DGS and (c,d) LiDAR-initialized 3DGS. Columns share log axes for 2D reprojection residuals and 3D ray--mesh correspondence errors. Vertical ticks on the P90 line in (d) mark 3D 90th-percentile errors of 24.6, 42.2, and 67.5~cm for rendered depth, triangulation, and Gaussian centers. Triangulation curves coincide across Gaussian reconstructions because tracks and cameras are shared.}
\label{fig:geometry}
\end{figure}

\hyperref[fig:efficiency]{Fig.~\ref*{fig:efficiency}} and \hyperref[tab:systems]{Table~\ref*{tab:systems}} highlight a clear separation in the accuracy--latency--storage trade-off across the 1,918 Cambridge Landmarks queries. Existing baselines occupy high-cost operating regimes: HLoc requires over 1.1~GB per scene and 0.87--1.65~s per query due to retrieval and learned matching, while refined STDLoc and ULF-Loc depend on original mapping images, semantic masks, and iterative query-time rendering (450.3 and 103.9~MB; 518.0 and 1,574.0~ms). By decoupling localization from Gaussian primitives and online rendering, both AnyGSLoc (25.4~MB, 74.2~ms) and AnyGSLoc+ (32.8~MB, 61.0~ms) are the only methods in the sub-10~cm, sub-100~ms regime (\hyperref[fig:efficiency]{Fig.~\ref*{fig:efficiency}}), cutting query time by 7--26\(\times\) and map storage by 3--18\(\times\) relative to STDLoc and ULF-Loc while raising R5 to 44.25\% and 45.40\%.

\looseness=-1
More importantly, comparing P95 TE against mean TE exposes distinct failure modes of two-stage refinement that median errors obscure. On St.~Mary's Church, ULF-Loc achieves 3.65~cm median TE yet suffers 59.23~m refined P95 TE (driving its five-scene P95 TE above 12~m), because local photometric alignment cannot escape wrong convergence basins when initial matches land on repetitive facades. Conversely, refining STDLoc slightly reduces P95 TE (88.90 to 76.15~cm) while more than quadrupling mean TE (75.06 to 311.15~cm), revealing severe optimization divergence on the hardest 5\% of queries. Single-stage AnyGSLoc and AnyGSLoc+ eliminate online refinement divergence altogether, bounding both tail metrics (45.69 and 51.97~cm P95 TE; 19.74 and 15.69~cm mean TE).

\begin{table}[!t]
\centering
\caption{Effects of Landmark Coordinate Sources}
\label{tab:geometry}
\begingroup
\footnotesize
\setlength{\tabcolsep}{3.0pt}
\renewcommand{\arraystretch}{1.00}
\begin{tabular*}{\linewidth}{@{}l@{\extracolsep{\fill}}rr@{}}
\toprule
Coordinate source & \makecell[c]{Median TE/RE \(\downarrow\)\\(cm/\(^\circ\))} & \makecell[c]{R5 \(\uparrow\)\\(\%)} \\
\midrule
\multicolumn{3}{l}{\textit{(a) Vanilla 3DGS}} \\
\addlinespace[1pt]
Gaussian centers & 9.978 / 0.141 & 37.83 \\
Rendered depth & 94.831 / 0.878 & 8.04 \\
Multiview triangulation & \textbf{7.950} / \textbf{0.119} & \textbf{46.21} \\
\midrule
\multicolumn{3}{l}{\textit{(b) MAtCha}} \\
\addlinespace[1pt]
Gaussian centers & 10.509 / 0.149 & 35.96 \\
Rendered depth & 9.459 / 0.153 & 31.12 \\
Multiview triangulation & \textbf{8.511} / \textbf{0.132} & \textbf{42.34} \\
\bottomrule
\end{tabular*}
\par\vspace{3pt}
\begin{minipage}{\linewidth}
\footnotesize\emph{Notes.} Render-only Cambridge results with fixed tracks, descriptors, and query processing. Selection is disabled. Each representation uses a common landmark pool: 421,224 points for vanilla 3DGS and 352,334 for MAtCha. Bold marks the best values within each group.\par
\end{minipage}
\endgroup
\end{table}

\begin{figure*}[t]
\centering
\includegraphics[width=\widefigurewidth]{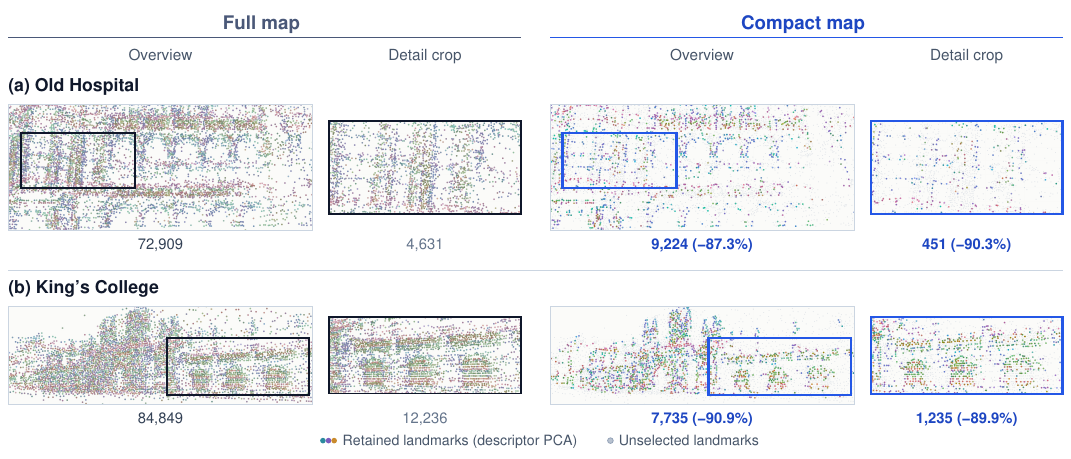}
\caption{Full and Compact Render-only maps of (a) Old Hospital and (b) King's College from matched viewpoints, colored in a shared per-scene descriptor-PCA basis over faint unselected landmarks in Compact views. Exact landmark counts and percentage reductions are labeled below each overview and detail crop (five-scene total reduction: \(-78.4\%\)).}
\label{fig:compact}
\end{figure*}

Finally, switching HLoc from real to rendered views at identical poses degrades median TE from 10.79 to 26.24~cm and collapses R5 from 26.10\% to 3.22\%. This drop shows that off-the-shelf SfM fails to transfer directly to Gaussian renderings: without artifact filtering, fixed-pose triangulation, and view-balanced fusion, rendering noise corrupts 3D structure and descriptor matching. Relative to rendered-reference HLoc, AnyGSLoc raises R5 by over 41~percentage points while cutting storage by 44\(\times\) and query time by 12\(\times\).

\subsection{Ablation Studies}\label{sec:ablations}

\subsubsection{Landmark Geometry}\label{sec:geometry-ablation}

To isolate the effect of landmark coordinates, we compare Gaussian centers, rendered-depth back-projections, and multiview triangulation \eqref{eq:triangulation}--\eqref{eq:robust-weights} for vanilla 3DGS \cite{gs3d} and geometry-oriented MAtCha \cite{matcha} (\hyperref[tab:geometry]{Table~\ref*{tab:geometry}}). Within each model, feature tracks, descriptors, and query processing are fixed, and landmark selection is disabled.

On vanilla 3DGS, rendered-depth back-projection suffers severe geometric drift (94.83~cm median TE, 8.04\% R5) because alpha-composited depths mix foreground floaters and background surfaces, whereas Gaussian centers remain offset from 2D corner locations (9.98~cm, 37.83\% R5). Multiview triangulation resolves both errors, reaching 7.95~cm median TE and 46.21\% R5. Surface regularization in MAtCha narrows the gap for rendered depth, yet triangulation still achieves the lowest median TE (8.51~cm) and highest R5 (42.34\%), confirming that surface smoothing alone does not guarantee geometrically consistent keypoint coordinates.

To verify this discrepancy directly in 3D, we evaluate 1,461 shared tracks on Temple Gate---one of our newly captured outdoor scenes with a LiDAR-derived reference mesh (\hyperref[sec:dataset-gt]{Sec.~\ref*{sec:dataset-gt}})---by intersecting calibrated observation rays with the mesh (\hyperref[fig:geometry]{Fig.~\ref*{fig:geometry}}). On phone-trained 3DGS, triangulation reduces median 3D error from 80.22~cm (rendered depth) and 9.34~cm (Gaussian centers) to 7.37~cm. Even when LiDAR initialization sharpens the underlying Gaussian geometry, triangulation retains the lowest median 3D error (7.37~cm) and reprojection residual (0.50~px), while its higher 90th-percentile error (42.16 vs.\ 24.56~cm) reflects depth uncertainty along narrow-baseline tracks---precisely the weakness that Pose-Aware Completion models via \eqref{eq:landmark-uncertainty}--\eqref{eq:image-and-pose-information}.

\subsubsection{Observation Filtering and Descriptor Fusion}\label{sec:filter-fusion}

\begin{table}[!t]
\centering
\caption{Effects of Observation Filtering and Descriptor Fusion}
\label{tab:filter-fusion}
\begingroup
\footnotesize
\setlength{\tabcolsep}{1.2pt}
\renewcommand{\arraystretch}{1.12}
\begin{tabular*}{\linewidth}{@{}c@{\extracolsep{\fill}}crrrrr@{}}
\toprule
Filter & Fusion & Points & \makecell[c]{Med. TE/RE\\(cm/\(^\circ\))} & \makecell[c]{Mean TE/RE\\(cm/\(^\circ\))} & \makecell[c]{P95 TE\\(cm)} & R5 (\%) \\
\midrule
\(\times\) & \(\times\) & 116,020 & 8.792/0.124 & 20.438/0.267 & 55.759 & 41.51 \\
\(\checkmark\) & \(\times\) & 121,379 & 8.883/0.124 & \textbf{19.178}/0.258 & 54.814 & 41.59 \\
\(\times\) & \(\checkmark\) & 116,020 & \textbf{8.533}/0.122 & 21.244/0.283 & 50.038 & \textbf{44.33} \\
\(\checkmark\) & \(\checkmark\) & 121,379 & 8.537/\textbf{0.121} & 19.740/\textbf{0.238} & \textbf{45.691} & 44.25 \\
\bottomrule
\end{tabular*}
\par\vspace{3pt}
\begin{minipage}{\linewidth}
\footnotesize\emph{Notes.} Render-only Compact maps on Cambridge. Filter: observation filtering using rendered cues. Fusion: view-balanced descriptor fusion (without fusion, each landmark uses a single-view descriptor). Fusion variants share landmarks and coordinates within each filtering condition, while filtering can change map size. Lower errors and higher R5 are better.\par
\end{minipage}
\endgroup
\end{table}

\begin{table}[!t]
\centering
\caption{Landmark Selection Ablation and Equal-Budget Comparison}
\label{tab:selection}
\begingroup
\footnotesize
\setlength{\tabcolsep}{1.5pt}
\renewcommand{\arraystretch}{1.12}
\begin{tabular*}{\linewidth}{@{}l@{\extracolsep{\fill}}rrrr@{}}
\toprule
Selection & Points & \makecell[c]{Med. TE/RE\\(cm/\(^\circ\))} & \makecell[c]{P95 TE\\(cm)} & R15 (\%) \\
\midrule
\multicolumn{5}{l}{\textit{(a) Selection stages}} \\
\addlinespace[1pt]
Full (reference) & 560,996 & 7.817/0.117 & 43.907 & 74.54 \\
Q & 96,256 & 8.997/0.123 & 57.900 & 71.68 \\
Q+C & 103,274 & 8.931/0.123 & 55.829 & 72.15 \\
Q+C+P (Compact) & 121,379 & \textbf{8.537}/\textbf{0.121} & \textbf{45.691} & \textbf{73.12} \\
\midrule
\multicolumn{5}{l}{\textit{(b) Equal-budget comparison}} \\
\addlinespace[1pt]
Spatial sampling & 121,379 & 14.222/0.197 & 95.939 & 59.04 \\
Reliability Top-K & 121,379 & 8.729/\textbf{0.119} & 56.497 & 71.99 \\
Track-Length Top-K & 121,379 & 9.144/0.124 & 49.582 & 71.93 \\
Q+C+P (Compact) & 121,379 & \textbf{8.537}/0.121 & \textbf{45.691} & \textbf{73.12} \\
\bottomrule
\end{tabular*}
\par\vspace{3pt}
\begin{minipage}{\linewidth}
\footnotesize\emph{Notes.} Render-only Cambridge results. Q, C, and P denote Quality Pruning, Coverage Completion, and Pose-Aware Completion. In (b), all strategies share matched per-scene budgets, with counts summed over the five scenes. Bold marks the best accuracy per panel (excluding Full); counts are not ranked.\par
\end{minipage}
\endgroup
\end{table}

\begin{figure*}[t]
\centering
\includegraphics[width=0.98\widefigurewidth]{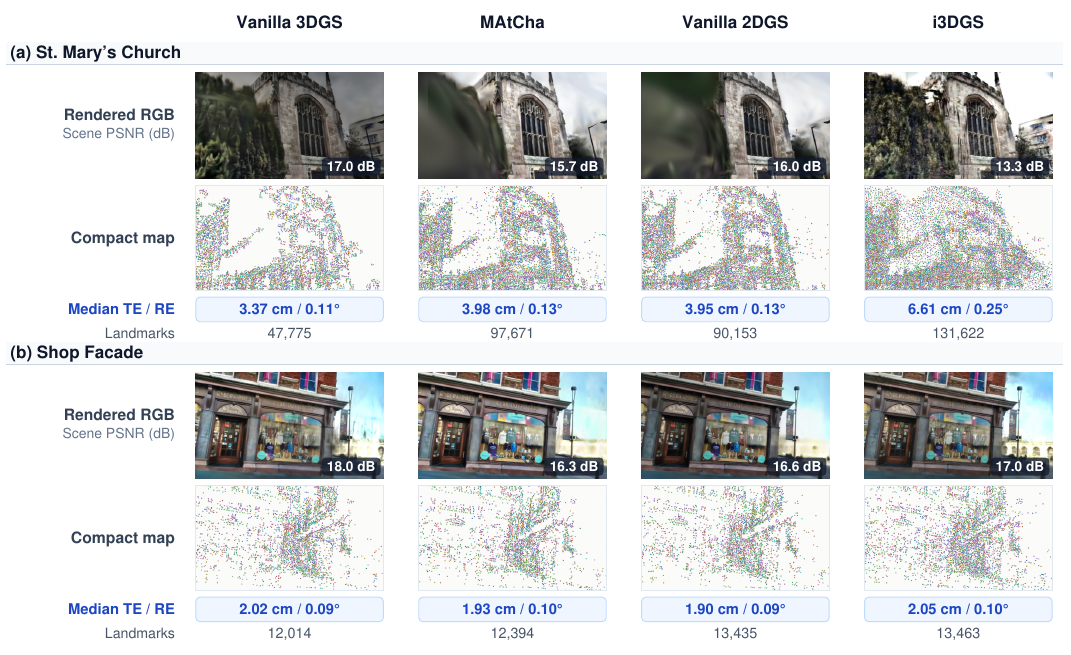}
\caption{Gaussian representations on (a)~St.~Mary's Church and (b)~Shop Facade, showing rendered RGB with scene PSNR, descriptor-PCA Compact maps, single-scene median TE/RE, and landmark counts. Accuracy remains stable despite PSNR and density differences.}
\label{fig:representations}
\end{figure*}

For each filtering setting, both fusion variants share identical 3D landmarks, isolating the effect of descriptor aggregation (\hyperref[tab:filter-fusion]{Table~\ref*{tab:filter-fusion}}). The two components play complementary roles: view-balanced fusion \eqref{eq:descriptor-fusion} primarily lifts fine-grained precision (raising R5 by nearly 3~percentage points to 44.25\% while lowering P95 TE) by preventing densely sampled trajectory segments from dominating landmark descriptors, whereas observation filtering \eqref{eq:observation-filtering} suppresses rendering-induced outliers before track chaining, cutting P95 TE further from 50.04 to 45.69~cm.

\subsubsection{Localization-Oriented Landmark Selection}\label{sec:selection-ablation}

Each selection stage addresses a distinct failure mode (\hyperref[tab:selection]{Table~\ref*{tab:selection}(a)}): Quality Pruning establishes a reliable core (57.90~cm P95 TE), Coverage Completion recovers under-supported viewpoints (55.83~cm), and Pose-Aware Completion delivers the largest tail-error drop to 45.69~cm P95 TE by reinforcing weakly constrained pose directions. At matched per-scene budgets (\hyperref[tab:selection]{Table~\ref*{tab:selection}(b)}), Compact reduces P95 TE relative to both Track-Length Top-K (45.69 vs.\ 49.58~cm) and Reliability Top-K (56.50~cm) while achieving the best median TE and R15, confirming that geometric complementarity matters beyond individual landmark scores.

Visually, Compact retains the Full map's structural skeleton (\hyperref[fig:compact]{Fig.~\ref*{fig:compact}}), cutting landmarks and storage by 78.4\% (117.1 to 25.4~MB/scene) while largely preserving both median and tail accuracy (8.54 vs.\ 7.82~cm median TE; 45.69 vs.\ 43.91~cm P95 TE; 73.12\% vs.\ 74.54\% R15).

\subsection{Map Construction Across Input and Feature Configurations}\label{sec:inputs}

\subsubsection{Observation Sources}\label{sec:observation-sources}

\begin{table}[!t]
\centering
\caption{Effects of Observation Sources on Map Construction}
\label{tab:inputs}
\begingroup
\footnotesize
\setlength{\tabcolsep}{1.1pt}
\renewcommand{\arraystretch}{1.08}
\begin{tabular*}{\linewidth}{@{}l@{\extracolsep{\fill}}rrrrr@{}}
\toprule
\makecell[l]{Observations/\\map} & \makecell[c]{Med. TE/RE\\(cm/\(^\circ\))} & \makecell[c]{Mean TE/RE\\(cm/\(^\circ\))} & \makecell[c]{R5\\(\%)} & \makecell[c]{Map/scene\\(MB)} & \makecell[c]{Time\\(ms)} \\
\midrule
Render-only Full & 7.817/0.117 & 21.124/0.236 & 46.95 & 117.14 & 77.22 \\
Render-only Compact & 8.537/0.121 & 19.740/0.238 & 44.25 & \textbf{25.35} & 74.19 \\
\midrule
Real-only Full & 7.249/0.124 & 13.712/0.212 & 43.94 & 110.04 & 59.68 \\
Real-only Compact & 7.706/0.123 & 14.404/0.211 & 42.31 & 71.62 & \textbf{57.04} \\
\midrule
Hybrid Full & \textbf{6.567}/\textbf{0.107} & \textbf{12.286}/\textbf{0.192} & \textbf{47.52} & 117.94 & 60.15 \\
Hybrid Compact & 8.282/0.119 & 15.689/0.212 & 45.40 & 32.79 & 61.01 \\
\bottomrule
\end{tabular*}
\par\vspace{3pt}
\begin{minipage}{\linewidth}
\footnotesize\emph{Notes.} Evaluated on the same Cambridge queries with a 2,048-detection per-view cap (all rendered, all real, or 1,024 each in Hybrid). Render-only and Hybrid correspond to AnyGSLoc and AnyGSLoc+. Full/Compact denote maps before/after selection; storage and time average equally across five scenes.\par
\end{minipage}
\endgroup
\end{table}

\begin{table}[!t]
\centering
\caption{Localization Maps from Different Gaussian Representations}
\label{tab:gaussian-inputs}
\begingroup
\footnotesize
\setlength{\tabcolsep}{2.0pt}
\renewcommand{\arraystretch}{1.00}
\begin{tabular*}{\linewidth}{@{}l@{\extracolsep{\fill}}rrrr@{}}
\toprule
\makecell[l]{Gaussian\\representation} & \makecell[c]{PSNR \(\uparrow\)\\(dB)} & \makecell[c]{Median TE/RE \(\downarrow\)\\(cm/\(^\circ\))} & \makecell[c]{R5 \(\uparrow\)\\(\%)} & \makecell[c]{Map/scene \(\downarrow\)\\(MB)} \\
\midrule
Vanilla 3DGS~\cite{gs3d} & \textbf{16.72} & \textbf{8.537}/\textbf{0.121} & \textbf{44.25} & \textbf{25.35} \\
MAtCha~\cite{matcha} & 15.46 & 8.844/0.132 & 42.07 & 39.26 \\
Vanilla 2DGS~\cite{gs2d} & 15.70 & 8.922/0.127 & 39.95 & 39.37 \\
i3DGS~\cite{i3dgs} & 15.14 & 10.858/0.175 & 30.29 & 48.92 \\
\bottomrule
\end{tabular*}
\par\vspace{3pt}
\begin{minipage}{\linewidth}
\footnotesize\emph{Notes.} Render-only Compact maps on Cambridge under the same downstream settings. PSNR is measured on mapping views. Map size is averaged with equal weight across the five scenes.\par
\end{minipage}
\endgroup
\end{table}

\begin{figure*}[t]
\centering
\includegraphics[width=0.98\widefigurewidth]{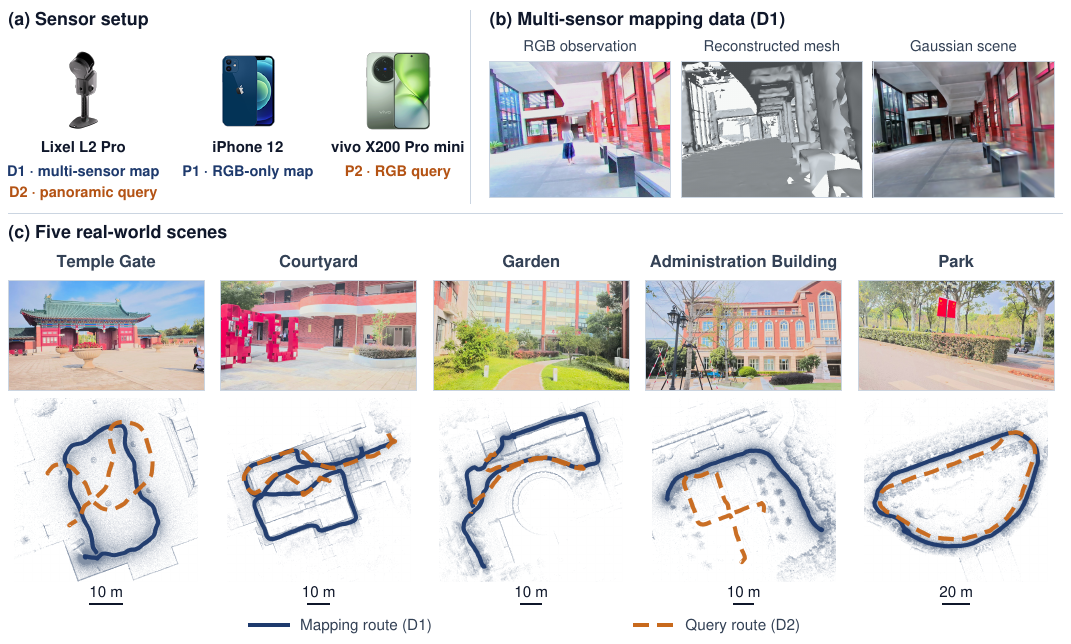}
\caption{Cross-device outdoor benchmark. (a) A handheld LiDAR--visual scanner and two smartphones capture first-session maps (D1/P1) and second-session queries (D2/P2), with dual-fisheye captures rectified into six perspective views per panorama. (b) Courtyard (Lixel L2 Pro, D1) illustrates RGB observations, reconstructed mesh geometry, and Gaussian scene reconstruction, whereas P1 uses RGB-only mapping. (c) Scene photographs and metric footprints show solid D1 mapping and dashed D2 query routes with 10~m and 20~m scale bars across all five scenes, where smartphones follow similar trajectories in each session.}
\label{fig:dataset}
\end{figure*}

At a shared per-view keypoint cap (\hyperref[tab:inputs]{Table~\ref*{tab:inputs}}), Render-only produces the smallest Compact maps (25.35~MB per scene, 44.25\% R5), whereas Real-only retains the lowest median and mean TE at nearly triple the Compact storage (71.62~MB) because real mapping photos contain richer high-frequency texture alongside transient clutter. Combining both sources in Hybrid (AnyGSLoc+) achieves the highest R5 (45.40\%) while cutting Compact storage by 54.2\% relative to Real-only (32.79~MB), as rendering-aware filtering and track screening prune unstable real-image detections while preserving real-image appearance cues. Compact query times stay within 57--75~ms across all three sources.

\subsubsection{Compatibility with Gaussian Reconstruction Methods}\label{sec:gaussian-compatibility}

\looseness=-1
Because AnyGSLoc consumes only calibrated RGB, opacity, and depth renderings, it applies uniformly across both slow per-scene optimization methods (vanilla 3DGS~\cite{gs3d}, MAtCha~\cite{matcha}, and vanilla 2DGS~\cite{gs2d}) and i3DGS~\cite{i3dgs}, a fast, near-feed-forward incremental reconstruction pipeline that requires only brief refinement (\hyperref[tab:gaussian-inputs]{Table~\ref*{tab:gaussian-inputs}}). Across Cambridge Landmarks, the three per-scene optimization methods deliver consistent accuracy (8.54--8.92~cm median TE, 39.95--44.25\% R5). Even when trading photometric fidelity (15.14~dB PSNR) for rapid scene construction with i3DGS, AnyGSLoc still recovers a reliable 10.86~cm Compact map. Per-scene results in \hyperref[fig:representations]{Fig.~\ref*{fig:representations}} remain within 1.90--2.05~cm on Shop Facade and 3.37--6.61~cm on St.~Mary's Church despite clear PSNR and landmark-density differences.

\subsubsection{Compatibility with Local Feature Extractors}\label{sec:feature-compatibility}

\begin{table}[!t]
\centering
\caption{Localization Maps Across Local Feature Extractors}
\label{tab:feature-extractors}
\begingroup
\fontsize{7.6}{9.0}\selectfont
\setlength{\tabcolsep}{1.5pt}
\renewcommand{\arraystretch}{1.06}
\begin{tabular*}{\linewidth}{@{}l@{\extracolsep{\fill}}rrrrr@{}}
\toprule
Extractor & \makecell[c]{Dim} & \makecell[c]{Med. TE/RE \(\downarrow\)\\(cm/\(^\circ\))} & \makecell[c]{R5 \(\uparrow\)\\(\%)} & \makecell[c]{Map \(\downarrow\)\\(MB)} & \makecell[c]{Time \(\downarrow\)\\(ms)} \\
\midrule
SuperPoint~\cite{superpoint} & 256 & \textbf{8.537}/\textbf{0.121} & \textbf{44.25} & 25.35 & 74.2 \\
XFeat~\cite{xfeat} & 64 & 8.647/0.134 & 39.09 & \textbf{12.67} & \textbf{46.6} \\
DISK~\cite{disk} & 128 & 9.629/0.137 & 38.69 & 15.94 & 164.0 \\
SIFT~\cite{sift} & 128 & 10.842/0.153 & 34.46 & 32.43 & 609.8 \\
\bottomrule
\end{tabular*}
\par\vspace{3pt}
\begin{minipage}{\linewidth}
\footnotesize\emph{Notes.} Render-only Compact maps on Cambridge (Vanilla 3DGS) under the same frozen mapping and selection settings (top 2,048 detections/view, unit-L2 descriptors). Metrics average equally across the five scenes; Time reports per-query core latency (SIFT runs extraction on CPU).\par
\end{minipage}
\endgroup
\end{table}

To verify that AnyGSLoc does not rely on a specific feature network, we replace self-supervised 256-D SuperPoint~\cite{superpoint} with three distinct paradigms---lightweight 64-D XFeat~\cite{xfeat}, policy-gradient-trained 128-D DISK~\cite{disk}, and handcrafted 128-D SIFT~\cite{sift}---while freezing all mapping, triangulation, fusion, selection, and matching hyperparameters on Cambridge Landmarks (\hyperref[tab:feature-extractors]{Table~\ref*{tab:feature-extractors}}). Every extractor returns valid poses for all 1,918 queries, achieving 8.54--10.84~cm median TE and 34.46--44.25\% R5 while cutting Full-map storage by 54.7--78.4\%. Notably, 64-D XFeat halves Compact map storage to 12.67~MB and reduces query latency to 46.6~ms while attaining even tighter tail errors (14.15~cm mean TE, 42.25~cm P95 TE) than SuperPoint, which retains the highest 5~cm recall (44.25\% R5). DISK reaches 9.63~cm median TE in 15.94~MB, with query latency dominated by feature extraction (127.1~ms out of 164.0~ms). Handcrafted SIFT achieves 10.84~cm median TE with zero neural components---surpassing published SIFT Active Search and HLoc in median accuracy (\hyperref[tab:cambridge]{Table~\ref*{tab:cambridge}})---though repetitive facades introduce heavier tail outliers under retrieval-free global matching and CPU extraction dominates latency (515.9~ms out of 609.8~ms).

\subsection{Real-World Evaluation}\label{sec:real-world}

\begin{table}[!t]
\centering
\caption{Cross-Device Localization on the Real-World Benchmark}
\label{tab:cross-device}
\begingroup
\footnotesize
\setlength{\tabcolsep}{0.9pt}
\renewcommand{\arraystretch}{1.10}
\begin{tabular*}{\linewidth}{@{}l@{\extracolsep{\fill}}rrrrr@{}}
\toprule
& \multicolumn{2}{c}{P2: Smartphone} & \multicolumn{2}{c}{D2: Panoramic} & \\
\cmidrule(lr){2-3}\cmidrule(lr){4-5}
Method / input & R15 (\%) & Time (ms) & R15 (\%) & Time (ms) & \makecell[c]{Map\\(MB)} \\
\midrule
\multicolumn{6}{l}{\textit{(a) D1: Scanner mapping}} \\
\addlinespace[1pt]
STDLoc~\cite{stdloc} & 24.11 & 1178.9 & 71.38 & 5743.2 & 440.2 \\
ULF-Loc~\cite{ulfloc} & 23.40 & 1301.9 & 80.20 & 6934.0 & 60.1 \\
AnyGSLoc+ (LiDAR-3DGS) & 50.04 & \textbf{124.5} & \textbf{83.26} & \textbf{1932.1} & 39.5 \\
AnyGSLoc+ (Vanilla 3DGS) & \textbf{50.98} & 128.8 & 82.92 & 2047.7 & \textbf{35.9} \\
\midrule
\multicolumn{6}{l}{\textit{(b) P1: Smartphone mapping}} \\
\addlinespace[1pt]
STDLoc~\cite{stdloc} & 40.30 & 1183.3 & 29.58 & 12929.5 & 724.8 \\
ULF-Loc~\cite{ulfloc} & 31.87 & 1286.5 & 48.55 & 7799.3 & 147.9 \\
AnyGSLoc+ (Vanilla 3DGS) & 50.95 & 100.3 & 45.25 & 2345.9 & \textbf{38.3} \\
AnyGSLoc+ (i3DGS) & \textbf{53.59} & \textbf{98.2} & \textbf{51.68} & \textbf{2335.0} & 39.0 \\
\bottomrule
\end{tabular*}
\par\vspace{3pt}
\begin{minipage}{\linewidth}
\footnotesize\emph{Notes.} First-session scanner/smartphone maps (D1/P1) localized by second-session smartphone/six-view panoramic queries (P2/D2). AnyGSLoc+ uses Hybrid Compact maps, and LiDAR-3DGS denotes LiDAR-initialized 3DGS. Baselines use refined outputs, with missing poses counted as R15 failures. Metrics weight all five scenes equally. Bold: best per mapping source.\par
\end{minipage}
\endgroup
\end{table}

\begin{figure*}[t]
\centering
\includegraphics[width=\widefigurewidth]{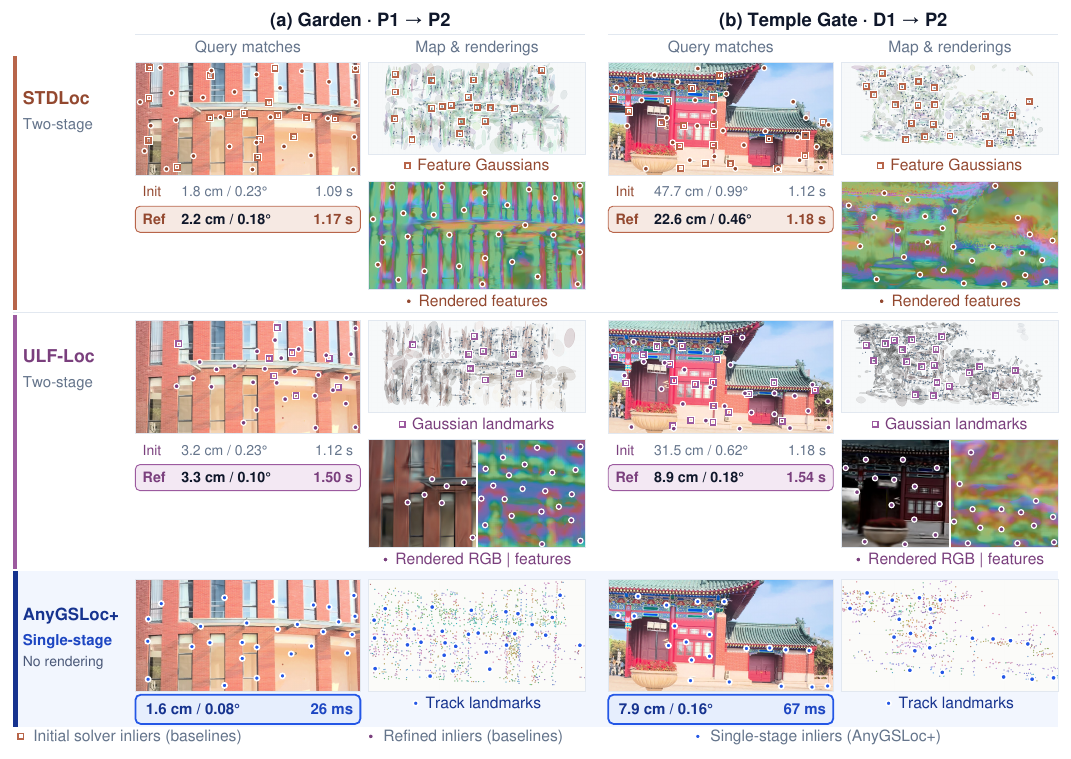}
\caption{Cross-device localization on (a)~Garden (P1 to P2) and (b)~Temple Gate (D1 to P2). Baselines show two-stage inliers on query-time renderings with cumulative initial and refined times; AnyGSLoc+ shows single-stage inliers on descriptor-PCA track landmarks without rendering.}
\label{fig:qualitative}
\end{figure*}

\subsubsection{Dataset and Ground Truth}\label{sec:dataset-gt}

We capture Temple Gate, Courtyard, Garden, Administration Building, and Park with a handheld XGRIDS Lixel L2 Pro, which integrates LiDAR, dual-fisheye cameras, an IMU, and RTK-GNSS (\hyperref[fig:dataset]{Fig.~\ref*{fig:dataset}}). The manufacturer reports a post-processed relative point-cloud accuracy of 1~cm RMSE for point pairs less than 100~m apart~\cite{xgrids_l2pro_specs}. The first session provides 1,777 scanner captures (D1) and 1,644 iPhone 12 images (P1) for mapping. The second session provides 1,045 scanner panoramas (D2) and 609 vivo X200 Pro mini images (P2) for evaluation.

The D1 reconstruction defines the common metric frame and provides the reference mesh used in \hyperref[fig:geometry]{Fig.~\ref*{fig:geometry}}. We use the scanner trajectories estimated by the manufacturer's multisensor SLAM system as reference trajectories and check their cross-session alignment against the scan geometry. For the smartphones, we calibrate each camera, register its image sequence to the scan geometry, and refine the resulting poses using multiview constraints, following ETH3D and LaMAR~\cite{eth3d,lamar}.

\subsubsection{Cross-Device Visual Localization}\label{sec:cross-device}

AnyGSLoc+ localizes D2 and P2 queries against D1 or P1 maps, combining 2D--3D matches from six calibrated perspective views in generalized-camera pose estimation (and timing all six views) for D2. On D1 scanner maps, AnyGSLoc+ more than doubles baseline P2 recall (50.0--51.0\% vs.\ 23.4--24.1\% R15) and leads on panoramic D2 queries (82.9--83.3\% R15), with LiDAR- and RGB-initialized 3DGS closely matched (\hyperref[tab:cross-device]{Table~\ref*{tab:cross-device}}). On P1 smartphone maps, vanilla 3DGS leads on P2 (50.95\% R15) while trailing ULF-Loc slightly on D2 (45.25\% vs.\ 48.55\%); switching to fast i3DGS raises recall to 53.59\% (P2) and 51.68\% (D2), surpassing all baselines on both query devices. Across all configurations, AnyGSLoc+ keeps maps compact (35.9--39.5~MB vs.\ 60.1--724.8~MB) and runs in 98--129~ms per phone query (9--13\(\times\) faster than STDLoc and ULF-Loc).

The cross-device queries in \hyperref[fig:qualitative]{Fig.~\ref*{fig:qualitative}} illustrate why rendering-based refinement behaves inconsistently under sensor and lighting shifts: it improves both errors at Temple Gate, yet increases translation error at Garden due to cross-session photometric mismatch. Single-stage geometric matching avoids this failure mode and yields the lowest errors in both examples.

\subsubsection{Application to Monocular VO Drift Suppression}\label{sec:sequential}

\begin{table}[!t]
\centering
\caption{Monocular VO Drift Suppression with Online Relocalization}
\label{tab:sequential}
\begingroup
\footnotesize
\setlength{\tabcolsep}{1.2pt}
\renewcommand{\arraystretch}{1.12}
\begin{tabular*}{\linewidth}{@{}l@{\extracolsep{\fill}}rrrr@{}}
\toprule
& \multicolumn{1}{c}{Anchored VO} & \multicolumn{3}{c}{VO + AnyGSLoc+} \\
\cmidrule(lr){2-2}\cmidrule(l){3-5}
Scene & \makecell[c]{RMSE \(\downarrow\)\\(cm)} & \makecell[c]{RMSE \(\downarrow\)\\(cm)} & \makecell[c]{R15 \(\uparrow\)\\(\%)} & \makecell[c]{Avail.\\(\%)} \\
\midrule
Garden & 163.4\,/\,777.1 & \textbf{5.5}\,/\,\textbf{10.2} & 95.8\,/\,89.1 & 97.4\,/\,97.4 \\
Courtyard & 90.6\,/\,117.6 & \textbf{6.2}\,/\,\textbf{22.5} & 96.4\,/\,45.8 & 97.5\,/\,97.5 \\
Temple Gate & 433.3\,/\,202.0 & \textbf{20.2}\,/\,\textbf{17.3} & 59.7\,/\,67.2 & 96.7\,/\,94.3 \\
Admin. Bldg. & 186.9\,/\,157.6 & \textbf{44.6}\,/\,\textbf{86.9} & 32.6\,/\,18.3 & 84.5\,/\,54.9 \\
Park & 330.7\,/\,637.2 & \textbf{73.2}\,/\,\textbf{16.0} & 24.0\,/\,76.9 & 85.7\,/\,98.9 \\
\midrule
Average & 241.0\,/\,378.3 & \textbf{30.0}\,/\,\textbf{30.6} & 61.7\,/\,59.5 & 92.4\,/\,88.6 \\
\bottomrule
\end{tabular*}
\par\vspace{3pt}
\begin{minipage}{\linewidth}
\footnotesize\emph{Notes.} Cells list D1/P1 results (scanner/smartphone maps) on the same 15~Hz P2 VO sequence. Anchored VO retains only initial alignment and scale. RMSE uses paired valid ground-truth timestamps, R15 (15~cm/5\(^\circ\)) counts missing poses as failures, and pose availability is the fraction of VO frames with map-frame poses. Scenes are equally weighted, and bold marks the lower RMSE between Anchored VO and VO+AnyGSLoc+ for each map source.\par
\end{minipage}
\endgroup
\end{table}

\begin{figure}[!t]
\centering
\includegraphics[width=0.978\linewidth]{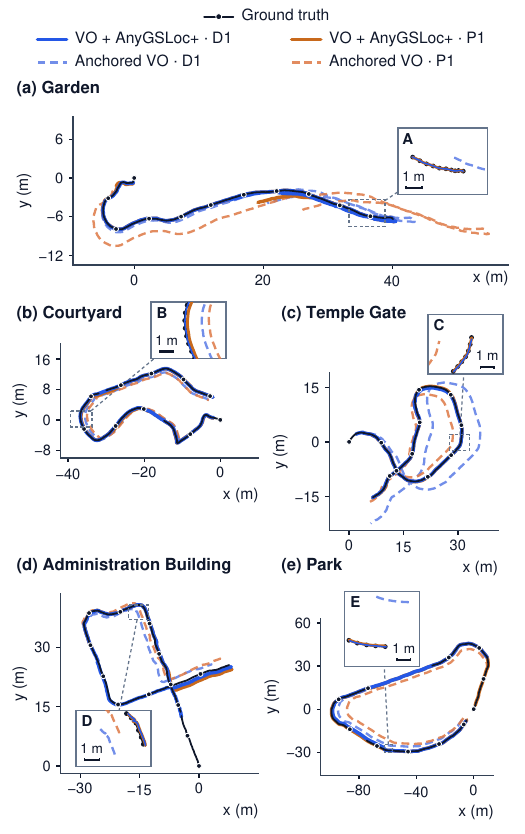}
\caption{Five P2 video trajectories localized against D1 scanner and P1 phone maps. Zoomed insets A--E with 1~m scale bars highlight local drift suppression.}
\label{fig:sequential}
\end{figure}

While \hyperref[tab:cross-device]{Table~\ref*{tab:cross-device}} compares single-frame relocalization, two-stage STDLoc and ULF-Loc take 1.18--1.30~s per phone query---nearly 20 frames at 15~Hz---with lower recall, limiting online VO use. As a downstream robotic application, we integrate AnyGSLoc+ (98--129~ms per query) with DPVO~\cite{dpvo} on five complete 15~Hz P2 videos, sharing the VO trajectory between D1 and P1. Initial global matches set alignment and scale for Anchored VO; online correction adds VO-guided local 2D--3D matching, periodic global relocalization, and robust windowed Sim(3) updates without post-hoc alignment across 1,213 queries (1,044 with ground truth; \hyperref[tab:sequential]{Table~\ref*{tab:sequential}}).

Compared with Anchored VO, global updates reduce position RMSE in all ten conditions (\hyperref[fig:sequential]{Fig.~\ref*{fig:sequential}}), cutting five-scene mean RMSE from 241.0 to 30.0~cm (D1) and from 378.3 to 30.6~cm (P1). On Park, P1 reaches 76.9\% R15 versus 24.0\% for D1; on Courtyard, D1 reaches 96.4\% versus 45.8\%, while both maintain 97.5\% pose availability, showing that higher R15 recall reflects tighter pose accuracy rather than more frequent localization updates. Even on the repetitive Administration Building facade, RMSE drops from 186.9 to 44.6~cm (D1) and from 157.6 to 86.9~cm (P1).

\textbf{Limitations.} Map quality still depends on sufficient fidelity in the input Gaussian scene, as lower-PSNR reconstructions reduce fine-grained recall (\hyperref[tab:gaussian-inputs]{Table~\ref*{tab:gaussian-inputs}}). Because selection evaluates coverage and pose information at the reference views, queries far outside the reference trajectory may receive weaker landmark support. Scenes dominated by repetitive facades or weak texture still exhibit residual drift (\hyperref[tab:sequential]{Table~\ref*{tab:sequential}}). Finally, our current evaluation focuses on individual scenes where global 2D--3D matching runs directly over the compact map; scaling to city-scale environments remains future work and would require spatial partitioning and a coarse place-recognition front-end to route queries to local submaps.

\FloatBarrier
\section{Conclusion}\label{sec:conclusion}

\looseness=-1
AnyGSLoc enables fast, accurate visual localization from prebuilt Gaussian scenes by constructing compact, standalone landmark maps offline via primitive-decoupled reconstruction. Rendered RGB, opacity, and depth cues filter unreliable detections before matching, while multiview triangulation determines landmark coordinates and view-balanced fusion reduces descriptor bias. Localization-oriented landmark selection retains complementary view support and pose constraints. The resulting maps enable single-stage 2D--3D localization without online Gaussian rendering, reference-image retrieval, or scene-specific feature training.

Across 24 public scenes and 5 new outdoor scenes, AnyGSLoc delivers state-of-the-art localization accuracy with bounded tail errors, compact storage, and sub-100~ms query latency, while generalizing across diverse Gaussian reconstruction methods and local feature extractors and suppressing drift in monocular visual odometry. Future work will explore offline viewpoint planning to strengthen viewpoint coverage and closer integration with multisensor robotic state estimation.

\renewcommand{\IEEEbibitemsep}{-1.0pt plus .1pt}
\bibliographystyle{IEEEtran}
\bibliography{references,bibliography_control}
\end{document}